\documentclass[10pt,twocolumn,letterpaper]{article}
\usepackage[letterpaper,width=6.875in,textheight=8.875in,top=1in]{geometry}
\usepackage[T1]{fontenc}
\usepackage{times}
\usepackage{amsmath,amssymb}
\usepackage{etoolbox}
\usepackage{xcolor}
\usepackage{graphicx}
\usepackage{booktabs,tabularx,array,multirow,makecell}
\usepackage{enumitem,placeins}
\usepackage[format=plain,labelformat=simple,labelsep=period,font=small]{caption}
\usepackage[font=footnotesize,skip=3pt,subrefformat=parens]{subcaption}
\usepackage[numbers,sort&compress]{natbib}
\usepackage[hidelinks]{hyperref}

\newcommand{\methodname}{\textsc{Scale3D}}

\AtBeginEnvironment{equation}{%
    \small
    \setlength{\abovedisplayskip}{4pt plus 1pt minus 1pt}%
    \setlength{\belowdisplayskip}{4pt plus 1pt minus 1pt}%
    \setlength{\abovedisplayshortskip}{2pt plus 1pt minus 1pt}%
    \setlength{\belowdisplayshortskip}{2pt plus 1pt minus 1pt}%
    \setlength{\jot}{2pt}%
}

\usepackage{amsmath,amsfonts,bm}

\def\eqref#1{equation~\ref{#1}}

\def\1{\bm{1}}

\DeclareMathAlphabet{\mathsfit}{\encodingdefault}{\sfdefault}{m}{sl}
\SetMathAlphabet{\mathsfit}{bold}{\encodingdefault}{\sfdefault}{bx}{n}

\newcommand{\firsttitleline}{SCALE3D: An Indoor Real-world Scene Dataset and Benchmark}
\title{\firsttitleline\\Beyond Room-scale}

\newlength{\titlelinewidth}
\author{%
    \resizebox{\titlelinewidth}{!}{%
        Yiming Hao\textsuperscript{1,*},
        Jiewen Xiao\textsuperscript{1,*},
        Jinjian Zhao\textsuperscript{1},
        Huanmin Huang\textsuperscript{2},
        Yaozhao Gu\textsuperscript{2},
        Yuancheng Zhou\textsuperscript{2},
        Xiaoguang Han\textsuperscript{1,3},
        Kun Zhou\textsuperscript{4,\ensuremath{\dagger}}%
    }\\[5pt]
    {\normalsize\makebox[0.78\titlelinewidth][s]{\textsuperscript{1}SSE, CUHKSZ\hfill
        \textsuperscript{2}QHFCT\hfill
        \textsuperscript{3}FNii-Shenzhen\hfill
        \textsuperscript{4}SAUP, Shenzhen University}}\\[4pt]
    {\small\textsuperscript{*}Equal contribution.\qquad
    \textsuperscript{\ensuremath{\dagger}}Corresponding author.}
}
\date{}
\makeatletter
\newcommand{\paperheading}{%
    \begin{center}
        \settowidth{\titlelinewidth}{\LARGE\bfseries\firsttitleline}%
        {\LARGE\bfseries\@title\par}
        \vspace{0.9em}
        {\large\lineskip .5em\begin{tabular}[t]{@{}c@{}}\@author\end{tabular}\par}
    \end{center}%
}
\makeatother
\hypersetup{
    pdftitle={SCALE3D: An Indoor Real-world Scene Dataset and Benchmark Beyond Room-scale},
    pdfauthor={Yiming Hao, Jiewen Xiao, Jinjian Zhao, Huanmin Huang, Yaozhao Gu, Yuancheng Zhou, Xiaoguang Han, Kun Zhou}
}

\renewenvironment{abstract}{%
    \par
    \centerline{\large\bfseries\abstractname}%
    \vspace{12pt}%
    \noindent\itshape\ignorespaces
}{%
    \par\vspace{12pt}%
}

\begin{document}
\raggedbottom
\twocolumn[{%
    \paperheading
    \begin{minipage}{\textwidth}
        \begingroup
\centering
\captionsetup{hypcap=false,skip=14pt}
\definecolor{teaserwall}{rgb}{0.600,0.725,0.847}
\definecolor{teasercolumn}{rgb}{0.886,0.675,0.208}
\definecolor{teaserdoor}{rgb}{0.816,0.400,0.357}
\definecolor{teasercurtainwall}{rgb}{0.239,0.643,0.624}
\definecolor{teaserstair}{rgb}{0.910,0.576,0.247}
\definecolor{teaserother}{rgb}{0.855,0.867,0.882}
\newcommand{\teaserkey}[2]{%
    \textcolor{#1}{\rule{0.9ex}{0.9ex}}\hspace{0.45em}#2%
}
\noindent\includegraphics[width=0.94\linewidth]{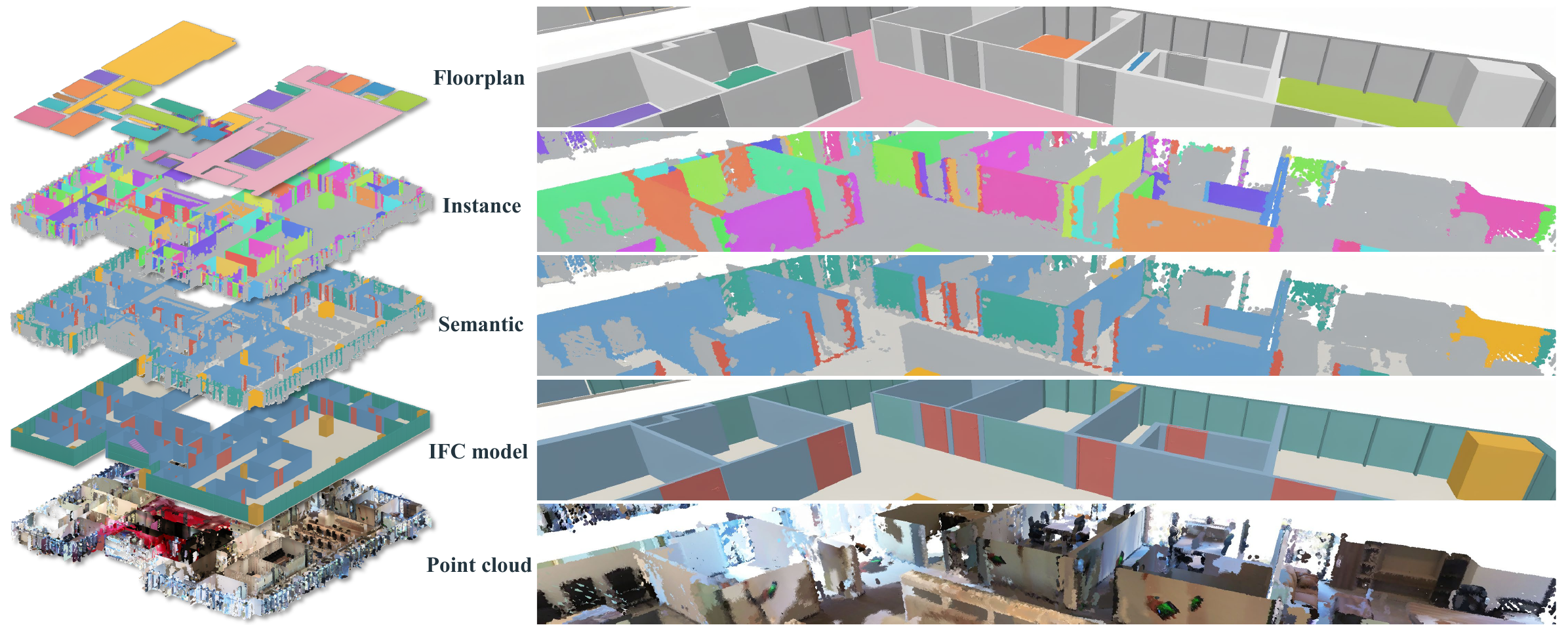}\par
\vspace{3pt}
{\footnotesize\sffamily
    \teaserkey{teaserwall}{Wall}\hspace{1.3em}%
    \teaserkey{teasercolumn}{Column}\hspace{1.3em}%
    \teaserkey{teaserdoor}{Door}\hspace{1.3em}%
    \teaserkey{teasercurtainwall}{Curtain wall}\hspace{1.3em}%
    \teaserkey{teaserstair}{Stair}\hspace{1.3em}%
    \teaserkey{teaserother}{Other}\par
}
\captionof{figure}{Illustration of a whole-floor scene from \textbf{\methodname{}}.}
\label{fig:teaser}
\endgroup

    \end{minipage}
    \vspace{8pt}
}]
\begin{abstract}
Indoor 3D scene understanding and generation have advanced rapidly, yet existing real-world datasets rarely combine whole-floor scans with structured architectural ground truth, limiting evaluation in large indoor environments. We introduce \textbf{\methodname{}}, a large-scale indoor dataset and benchmark pairing terrestrial laser scans with professionally constructed and precisely aligned IFC models. It contains 81 floors covering over 178,000 m$^2$ across diverse building types, capturing real scan artifacts and large-scale spatial structures. To evaluate models under these realistic whole-floor conditions, we establish benchmarks for scan-to-CAD reconstruction, semantic and instance segmentation, and floorplan estimation. Room-scale models generalize poorly to whole floors; fine-tuning on \methodname{} improves performance.
\par\smallskip
\noindent\textnormal{\textbf{Project Page}\enspace
\href{https://ex2333.github.io/scale3d/}{\nolinkurl{ex2333.github.io/scale3d/}}}
\end{abstract}

\section{Introduction}
\label{sec:intro}

\ifdefined\datasetpipelineinserted\else
\gdef\datasetpipelineinserted{}
\begin{figure*}[t]
    \centering
    \includegraphics[trim=0bp 2bp 0bp 2bp,clip,width=\textwidth]{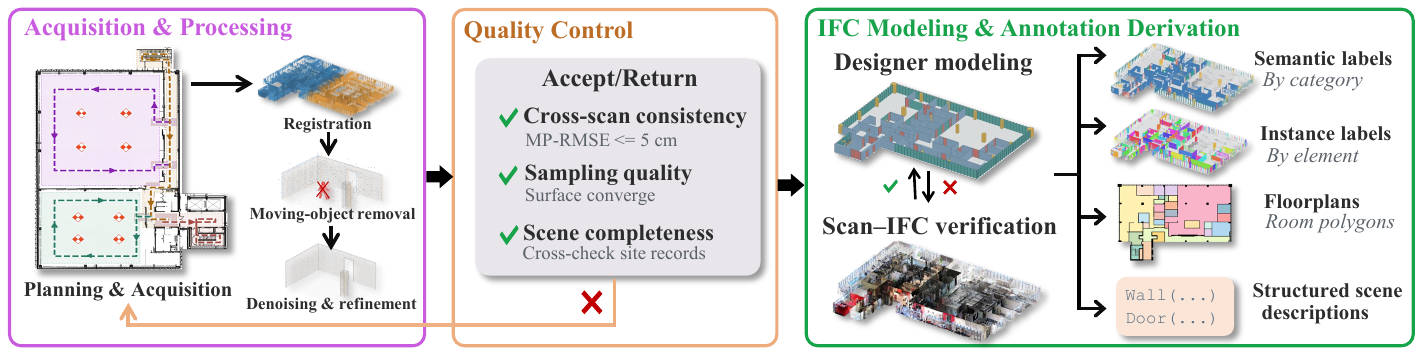}
    \caption{\textbf{Dataset construction pipeline of \methodname{}.} Acquisition and processing, quality control, and scan-aligned IFC modeling yield consistent architectural annotations.}
    \label{fig:dataset_pipeline}
\end{figure*}
\fi

Indoor 3D scene understanding and generation have advanced rapidly, supported by datasets such as ScanNet~\citep{dai2017scannet}. However, existing datasets and benchmarks primarily cover room- or apartment-scale scenes, limiting both training data and evaluation for large real-world floors. In these environments, long corridors, extended walls, and large open areas require models to connect distant observations and maintain geometric continuity despite occlusion and missing geometry. Locally plausible predictions may therefore produce disconnected walls or inconsistent layouts when combined.

Training and evaluation in this setting require real observations paired with coherent architectural ground truth. Existing datasets provide complementary forms of supervision. S3DIS~\citep{armeni2016s3dis} includes large indoor spaces with semantic annotations, but semantic labels alone do not define the architectural geometry needed for reconstruction. Structured3D~\citep{zheng2020structured3d} provides rich structural annotations in synthetic scenes, but does not capture the full complexity of real scanning conditions. Combining whole-floor coverage, real acquisition artifacts, and aligned architectural models remains an important data gap. 

We introduce \methodname{} (Figure~\ref{fig:teaser}) to address this gap. The dataset contains approximately 81 floors covering over 178,000 m$^2$, captured with terrestrial laser scanners across commercial, office, lobby, parking, and rooftop spaces. We hire professional architects to manually construct Industry Foundation Classes (IFC)~\citep{buildingsmartIFC} models of the main architectural structures directly against the scans, maintaining precise alignment throughout modeling. This pairs observations containing real noise, occlusion, and missing geometry with structured architectural ground truth, enabling models to learn the correspondence between incomplete scans and coherent floor-level structures.

To study how this data supports both understanding and generation, we establish benchmarks for scan-to-CAD reconstruction, semantic and instance segmentation, and floorplan estimation. These tasks cover point-wise recognition, instance grouping, and architectural reconstruction on the same whole-floor scenes. Experiments show that models trained on room-scale data generalize poorly, while fine-tuning on \methodname{} consistently improves performance, demonstrating the value of data that captures large-scale architectural structures and spatial relationships.

Our contributions are threefold:
\begin{itemize}[leftmargin=*]
    \item We introduce \textbf{\methodname{}}, comprising approximately 81 real-world floors and over 178,000 m$^2$ of laser scans paired with professionally constructed, precisely aligned IFC models.
    \item We establish benchmarks for scan-to-CAD reconstruction, semantic and instance segmentation, and floorplan estimation in large indoor scenes.
    \item We demonstrate the limitations of room-scale models on these scenes and the consistent benefits of fine-tuning on \methodname{}.
\end{itemize}

\section{Related Work}
\label{sec:related_work}

\paragraph{3D Scene Datasets and Benchmarks.}
Existing indoor datasets vary in spatial scale and supervision. Real indoor scans provide semantic or geometric annotations~\citep{dai2017scannet,armeni2016s3dis,chang2017matterport3d,yeshwanth2023scannetpp,baruch2021arkitscenes}, while synthetic datasets offer structural supervision~\citep{zheng2020structured3d}. Other benchmarks align real scans with object CAD models~\citep{liu2024lasa} or support architectural and layout reconstruction~\citep{liu2025bimnet,chamseddine2026bimstruct3d,bieri2025houselayout3d}. However, diverse real whole-floor scans paired with coherent architectural models remain limited. \methodname{} expands this setting to 81 floors covering over 178,000\,m$^2$, with aligned IFC models supporting reconstruction and scene-understanding benchmarks.

\paragraph{Architectural Scan-to-CAD Generation.}
Geometry-based approaches reconstruct walls and layouts through geometric constraints and optimization~\citep{ochmann2019volumetric}. Scan-to-BIM~\citep{campagnolo2023} combines learned semantic segmentation with geometric processing to reconstruct BIM elements. Learning-based methods predict room polygons or structured layouts from point clouds and projected representations~\citep{yue2023roomformer,liu2024polyroom,sun2025polygraph,phung2026raster2seq}. Recent methods further explore structured 3D generation and topology-aware reconstruction~\citep{avetisyan2024scenescript,mao2025spatiallm,chamseddine2026bimstruct3d,bieri2025houselayout3d}. Our benchmark evaluates these paradigms under real whole-floor conditions, where long-range geometric consistency becomes critical.

\paragraph{3D Scene Understanding.}
Point-cloud understanding combines scalable architectures~\citep{qi2017pointnetpp,choy2019minkowski,wu2024ptv3,yue2026litept} with transferable pretraining~\citep{xie2020pointcontrast,wu2024ppt,wu2025sonata,zhang2025concerto,zhang2026utonia}. Instance segmentation further models object-level structure~\citep{jiang2020pointgroup,kolodiazhnyi2024oneformer3d,yao2026lassm,lu2025relation3d}. \methodname{} complements these efforts by evaluating semantic and instance understanding on whole-floor scans and studying how room-scale training transfers to substantially larger indoor environments.

\section{\methodname{}}
\label{sec:dataset}

\paragraph{Overview.}
The construction of \methodname{} follows a quality-controlled pipeline that links real whole-floor observations to structured architectural supervision.
As illustrated in Figure~\ref{fig:dataset_pipeline}, the pipeline comprises three stages.
First, professional surveyors acquire overlapping scans across complete floors and register and process them into geometrically unified whole-floor point clouds.
Second, each reconstructed floor is evaluated for cross-scan consistency, sampling quality, and scene completeness, and only scans satisfying all acceptance criteria proceed to annotation.
Third, professional architects construct scan-aligned IFC models from the validated point clouds, which serve as a unified source for semantic and instance annotations, floorplans, and structured scene descriptions.
Together, these stages establish consistent correspondence between real scanned observations, coherent architectural models, and multiple forms of downstream supervision.
All processed point clouds and IFC models will be publicly released after anonymization.

\subsection{Whole-Floor Data Acquisition and Processing}
\label{sec:data_acquisition}

Our acquisition procedure is designed to obtain continuous whole-floor coverage while maintaining reliable connectivity between locally acquired observations.
Professional surveying engineers first inspect each site, review available building layouts, and divide the floor into overlapping acquisition regions with routes spanning rooms, corridors, junctions, and open spaces.
Whole-floor observations are acquired using XGRIDS Lixel L2 Pro handheld SLAM laser scanners~\citep{xgridsLixelL2Pro}, together with panoramic images and site videos.
Registration markers are distributed across the floor to provide reliable correspondences between overlapping observations.

The acquired scan segments are transformed into a common floor-level coordinate system using shared registration markers and architectural correspondences, such as wall and column corners, followed by ICP refinement in LixelStudio~\citep{besl1992icp,xgridsLixelStudio}.
Moving-object points and isolated outliers are removed during processing.
The registered geometry is then colorized using the simultaneously captured panoramic images and downsampled to a spatial resolution of 5\,mm.
The resulting RGB point clouds are exported in LAS format~\citep{asprs2019las} and passed to the quality-control stage.

\subsection{Geometric Quality Control}
\label{sec:geometric_qc}

Before architectural modeling, we verify that each reconstructed floor provides geometrically consistent, sufficiently sampled, and spatially complete observations.
We assess three complementary aspects: \emph{cross-scan registration consistency}, \emph{sampling quality}, and \emph{scene completeness}.

For cross-scan consistency, we select $N=78$ corresponding architectural feature-point pairs from overlapping scans, including wall and column corners.
Let $\mathbf{p}_i$ and $\mathbf{q}_i$ denote a corresponding pair in the common floor-level coordinate system.
We compute the matching-point root mean squared error (MP-RMSE):
\begin{equation}
    \mathrm{MP\mbox{-}RMSE}
    =
    \sqrt{
    \tfrac{1}{N}
    \textstyle\sum_{i=1}^{N}
    \lVert
        \mathbf{p}_i-\mathbf{q}_i
    \rVert_2^2
    }.
    \label{eq:mp_rmse}
\end{equation}
A floor is accepted only if \mbox{MP-RMSE $\leq$ 5\,cm}.

Registration accuracy alone does not guarantee sufficient observation quality.
We therefore additionally inspect the reconstructed scans against panoramic images, site videos, building layouts, and acquisition records to identify sparse or fragmented surfaces, missing regions, and disconnected transitions.
Scans with registration errors are refined, local artifacts are reprocessed, and incomplete regions are reacquired.
Only floors satisfying all three requirements proceed to IFC modeling.

\subsection{Scan-Aligned IFC Modeling and Annotation}
\label{sec:ifc_annotation}

Given the validated whole-floor scans, professional architects manually construct Industry Foundation Classes (IFC) models in Autodesk Revit~\citep{autodeskRevit}.
The scan serves as the primary geometric reference for the positions, dimensions, orientations, and extents of architectural components, while architectural constraints are imposed to maintain valid topology and structural connectivity.
For example, adjoining components are required to form consistent junctions without unintended gaps.
The resulting IFC models therefore provide coherent architectural representations while remaining geometrically grounded in real observations.

Our IFC ontology contains six architectural element types: walls, doors, columns, curtain walls, mullions, and staircases.
Furniture, piping networks, and building equipment are excluded from architectural reconstruction.
When observations are sparse because of occlusion or reflective surfaces, panoramic images and site videos are used as complementary evidence for resolving element existence, identity, and structural continuity.
All reconstructed IFC models undergo expert review and scan--model consistency verification before final acceptance.

The validated IFC representation serves as a unified source for downstream supervision.
For semantic and instance segmentation, architectural scan points are associated with their corresponding IFC elements, providing element categories and instance identities.
Points close to element boundaries are associated using a 2\,cm tolerance; when both wall and non-wall elements are compatible, the non-wall label takes precedence to preserve smaller architectural components.
Floorplans are generated from the same IFC representation and subsequently inspected and corrected by professional architects to remove open boundaries, invalid partitions, and topological inconsistencies.
We additionally encode IFC elements as parameterized constructor calls containing geometric attributes and inter-element references, providing structured supervision for architectural scene modeling.

\subsection{Dataset Statistics and Characteristics}
\label{sec:data_statistics}

\methodname{} contains 81 whole-floor scenes from 12 buildings, covering more than 178,000\,m$^2$ across commercial, office, lobby, parking, and rooftop environments.
Each scene contains a processed real-world point cloud together with a scan-aligned IFC model, semantic and instance annotations, a verified floorplan, and structured scene descriptions.
Because these modalities originate from the same architectural representation, they provide mutually consistent supervision across understanding and generation tasks.

The released point clouds contain 11.03 billion points in total at 5\,mm resolution, averaging 136.2 million points per scene.
The aligned IFC models contain 57,418 architectural element instances across the six annotated categories, averaging 708.9 elements per scene.
The average captured floor area is approximately 2,200\,m$^2$, with 18.0 rooms per floor on average.

\begin{figure}[tb]
    \centering
    \captionsetup{skip=1pt}
    \includegraphics[trim=0bp 6bp 0bp 2bp,clip,width=\linewidth,height=0.175\textheight,keepaspectratio]{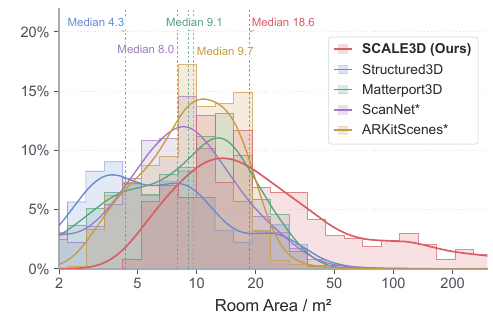}
    \caption{\textbf{Room-area distributions across indoor datasets.}
    \methodname{} exhibits a larger median room area and a heavier tail toward large indoor spaces.}
    \label{fig:dataset-scale-distributions}
\end{figure}

Beyond its overall size, \methodname{} provides substantially broader indoor spatial coverage than commonly used room-centric datasets.
As shown in Figure~\ref{fig:dataset-scale-distributions}, its median room area is 18.6\,m$^2$, compared with 4.3--9.7\,m$^2$ for Structured3D, Matterport3D, ScanNet, and ARKitScenes~\citep{zheng2020structured3d,chang2017matterport3d,dai2017scannet,baruch2021arkitscenes}.
The distribution also exhibits a heavier tail toward large indoor spaces.
For ScanNet and ARKitScenes, scan footprints are used as proxies for room extent.

These floor-scale scenes contain connected sequences of rooms, long corridors, extended architectural elements, and large open spaces, preserving spatial relationships over substantially larger extents than isolated room observations.
This setting enables evaluation of semantic understanding and structured architectural reconstruction under realistic whole-floor conditions.
Additional construction and annotation details are provided in Appendix~\ref{app:dataset-construction}.

\section{Whole-Floor Scan-to-CAD Reconstruction}
\label{sec:scan_to_cad}

\begin{figure*}[t]
    \centering
    \includegraphics[trim=19bp 57bp 26bp 187bp,clip,width=\textwidth,height=0.212\textheight,keepaspectratio]{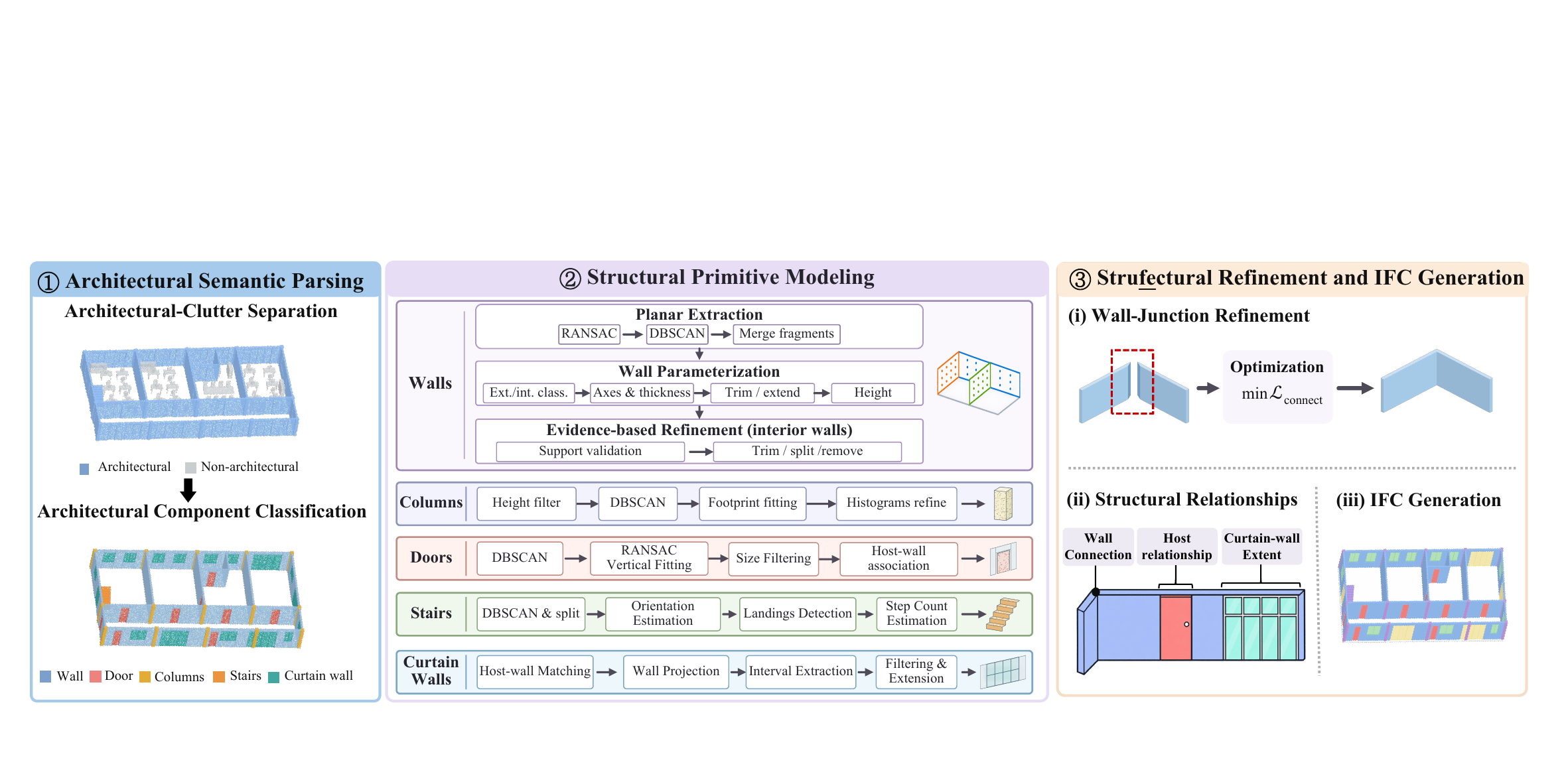}
    \caption{\textbf{Scene CAD abstraction pipeline.} Two-stage semantic segmentation extracts architectural labels. Geometric processing initializes wall geometry, refines walls using point support and the connectivity objective (Eq.~\ref{eq:wall_connectivity}), and fits components before IFC export. The four views share one layout.}
    \label{fig:scene-cad-workflow}
\end{figure*}

Section~\ref{sec:dataset} establishes \methodname{} with real whole-floor point clouds and their scan-aligned IFC annotations, providing a unified basis for evaluating structured architectural reconstruction.
Building on this representation, we study \emph{whole-floor scan-to-CAD reconstruction}, which aims to recover explicit architectural components, their parametric geometry, and structural relationships directly from real scanned observations.
Compared with isolated room-scale reconstruction, whole-floor scenes span substantially larger spatial extents and contain heavier clutter, occlusion, and fragmented observations, making it challenging to recover geometrically complete and topologically coherent CAD models from raw point clouds.

To establish a practical baseline on \methodname{}, we develop a cascaded pipeline that progressively transforms whole-floor point clouds into structured IFC models.
As illustrated in Figure~\ref{fig:scene-cad-workflow}, the pipeline consists of three stages.
First, architectural semantic parsing removes non-architectural objects (e.g., furniture, decorations, and movable equipment) from the scanned scene and identifies building components such as walls, columns, doors, stairs, and curtain walls.
Second, points belonging to each architectural category are grouped into component instances and fitted with corresponding parametric geometric primitives.
Third, the estimated primitives are refined using point-cloud support and architectural relationships, such as wall connectivity and door-to-wall associations, and are finally converted into parametric IFC elements.
The resulting pipeline therefore transforms cluttered point-cloud observations into an editable architectural model with explicit component geometry and structural relationships.

\begin{figure*}[t]
    \centering
    \includegraphics[width=\textwidth,height=0.65\textheight,keepaspectratio,trim=42bp 30bp 27bp 18bp,clip]{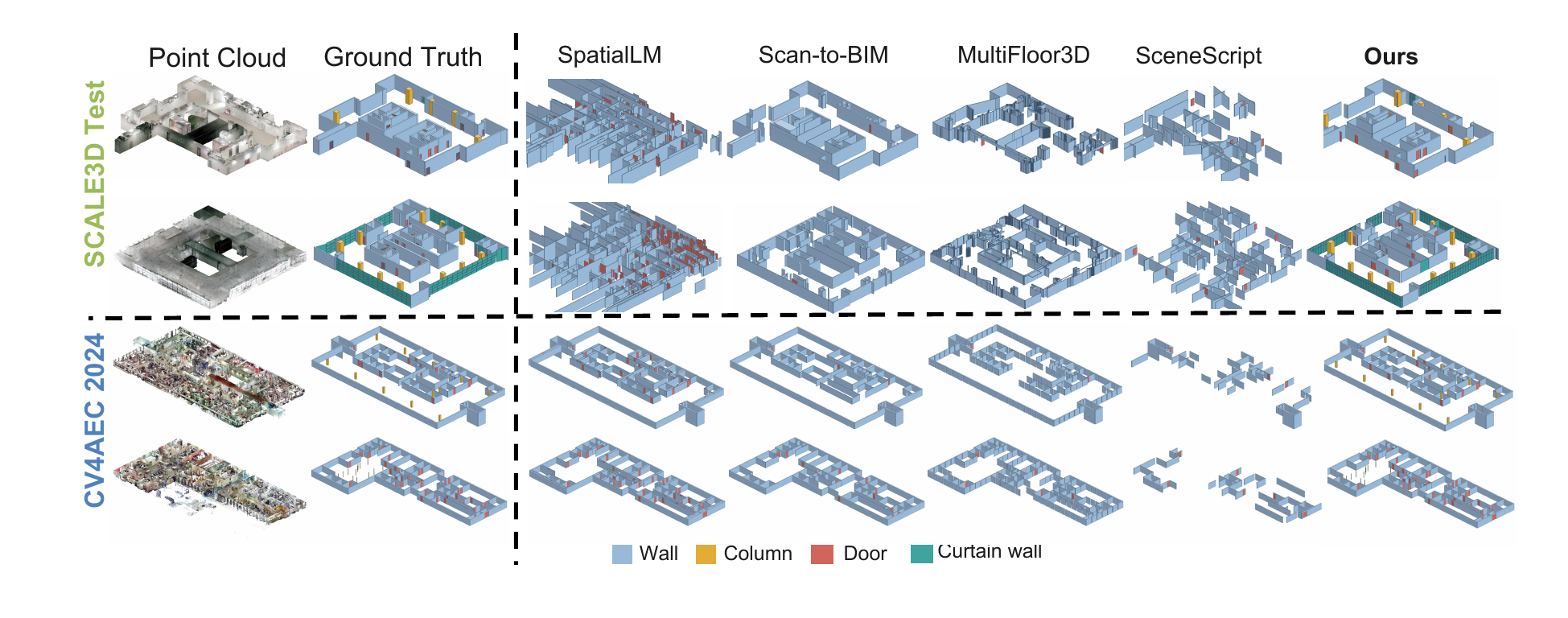}
    \caption{IFC reconstruction comparisons. Our pipeline better preserves long walls and connected layouts on both datasets.}
    \label{fig:ifc-reconstruction-comparison}
\end{figure*}

\subsection{Architectural Semantic Parsing}
\label{sec:semantic_parsing}

Recovering structured architectural geometry from a real whole-floor scan first requires reliable identification of architectural evidence.
This is challenging in occupied buildings because furniture, decorations, and other non-architectural objects introduce substantial clutter and frequently occlude walls, doors, and other structural components.
Moreover, the strong imbalance between abundant non-architectural points and individual architectural categories can dominate direct multiclass training.
We therefore adopt a two-stage semantic parsing strategy that first separates architectural structure from clutter and then distinguishes individual architectural categories.
Because directly processing an entire floor would require substantial downsampling, we further perform inference over overlapping spatial windows to preserve local geometric detail.

\paragraph{Architectural--clutter separation.}
We first train a binary model to distinguish architectural structure from non-architectural objects.
This stage suppresses most furniture and decorative clutter while retaining candidate points associated with the building structure, reducing the imbalance and interference faced by subsequent component classification.
The resulting architectural subset therefore provides a cleaner input for fine-grained semantic prediction.

\paragraph{Architectural component classification.}
Given the retained architectural points, a second semantic model predicts component categories, including walls, columns, doors, curtain walls, and stairs.
Separating clutter removal from component classification allows the second stage to focus on distinctions among structurally meaningful categories rather than the dominant non-architectural background.
The resulting point-wise semantic predictions provide the local evidence from which explicit architectural components are subsequently modeled.

\paragraph{Whole-floor inference.}
Processing an entire floor within sequence-length and computational limits would require aggressive downsampling, which can blur corners and structural boundaries and further weaken observations of sparsely sampled components such as curtain walls.
We therefore partition each floor into overlapping \mbox{40\,m $\times$ 40\,m} windows with a 5\,m overlap and process them independently.
For points appearing in multiple windows, we average their predicted class-probability vectors and assign the class with the highest mean probability.
This sliding-window strategy preserves local geometric detail while producing a consistent semantic prediction over the complete floor.
Together, the two-stage parsing and whole-floor inference procedure transform the cluttered input scan into point-wise architectural evidence.
However, semantic labels alone do not specify component instances, geometric extent, or parametric structure.
We therefore next convert these predictions into explicit architectural primitives.

\subsection{Structural Primitive Modeling}
\label{sec:primitive_modeling}

Starting from the predicted semantic labels, we group points into component instances and estimate category-specific geometric primitives.
The modeling process follows a common principle: semantic evidence is first spatially grouped, then fitted with an appropriate geometric representation, and finally refined according to support from the original observations.
Walls are processed first because they define the dominant floor-level layout and provide structural references for hosted components such as doors and curtain walls.

\begin{table}[tb]
  \centering
  \caption{Whole-floor CAD reconstruction results.}
  \label{tab:ifc_metrics}

  \fontsize{8}{8.8}\selectfont
  \setlength{\tabcolsep}{1.0pt}
  \renewcommand{\arraystretch}{0.94}
  \setlength{\aboverulesep}{0.7pt}
  \setlength{\belowrulesep}{0.7pt}

  \resizebox{0.95\linewidth}{!}{%
  \begin{tabular}{@{}llcccc@{}}
  \toprule
  Dataset & Method
  & 3D IoU$\uparrow$
  & F1@5cm$\uparrow$
  & F1@10cm$\uparrow$
  & F1@20cm$\uparrow$ \\
  \midrule

  \multirow{5}{*}{\makecell[c]{\textbf{\methodname{}}\\\textbf{test}}}
  & SpatialLM~\citep{mao2025spatiallm}
  & 8.8 & 6.7 & 7.2 & 9.5 \\
  & SceneScript~\citep{avetisyan2024scenescript}
  & 7.6 & 6.5 & 7.4 & 9.6 \\
  & Scan-to-BIM~\citep{campagnolo2023}
  & 36.1 & 33.2 & 47.9 & 51.1 \\
  & MultiFloor3D~\citep{bieri2025houselayout3d}
  & 20.8 & 28.5 & 37.3 & 46.2 \\
  & \textbf{Ours}
  & \textbf{65.8} & \textbf{66.1}
  & \textbf{74.7} & \textbf{81.2} \\

  \midrule

  \multirow{5}{*}{\makecell[c]{\textbf{CV4AEC}\\\textbf{2024}}}
  & SpatialLM~\citep{mao2025spatiallm}
  & 8.5 & 6.9 & 7.4 & 8.0 \\
  & SceneScript~\citep{avetisyan2024scenescript}
  & 7.7 & 5.1 & 7.2 & 8.9 \\
  & Scan-to-BIM~\citep{campagnolo2023}
  & 37.0 & 38.7 & 47.3 & 50.1 \\
  & MultiFloor3D~\citep{bieri2025houselayout3d}
  & 32.5 & 41.9 & 52.6 & 61.2 \\
  & \textbf{Ours}
  & \textbf{55.4} & \textbf{52.7}
  & \textbf{64.8} & \textbf{76.5} \\

  \bottomrule
  \end{tabular}%
  }
\end{table}

\paragraph{Walls.}
We first extract planar patches from semantic wall points using RANSAC and separate spatially disconnected regions on each plane using DBSCAN~\citep{fischler1981ransac,ester1996dbscan}.
Fragments sharing a common plane and approximately collinear horizontal traces are consolidated into wall instances, with minimum patch dimensions of 0.5\,m and 0.3\,m.
These operations convert fragmented point-wise wall evidence into candidate planar wall structures.

We further distinguish exterior and interior walls to account for their different geometric characteristics.
Rays are cast toward the building center every 2\,m along the horizontally projected scene convex hull at the scene mid-height.
The first wall intersected by a ray with a ray--wall-plane angle of at least 10$^\circ$ is identified as an exterior wall, while the remaining candidates are treated as interior walls.
Opposite planar faces are paired to estimate wall thickness using thresholds of 0.127\,m and 0.2\,m for interior and exterior walls, respectively, and the paired faces define horizontal wall center axes.

The longitudinal extent of each wall is then adjusted according to the original semantic evidence.
Unsupported axis extensions are trimmed, while incomplete axes may be extended by up to 0.9\,m.
Adjacent walls are recorded at both endpoints, providing candidate connectivity relations for subsequent topology refinement.
Candidates with refined axis lengths no greater than 1\,m are removed.
For each retained wall, the lowest observed point determines its base elevation, and an empirical 0.1\,m margin is added to its estimated height.
This stage yields an initial set of parametric wall primitives that captures the dominant floor-level structure.

\paragraph{Evidence-based wall refinement.}
The initial wall primitives may still contain unsupported fragments caused by noisy semantic predictions or incomplete local fitting.
We therefore further validate interior walls against their original point-cloud support.
Each wall axis is divided into 0.3\,m bins, and a bin is considered supported when semantic wall points occupy its footprint expanded laterally by 0.1\,m.
Walls with fewer than half of their bins supported are removed, while the remaining walls are trimmed or split into contiguous supported intervals.
Exterior walls are retained without this filtering because their observations are more frequently incomplete near building boundaries.
This support-based refinement suppresses spurious wall segments while preserving the dominant structural layout.
The resulting wall primitives then provide the geometric reference for estimating the remaining architectural components.

\paragraph{Columns.}
Column points are first filtered using RANSAC plane fitting and height constraints to remove floor- or ceiling-mounted fixtures that may have been misclassified as columns, such as air-conditioning units.
DBSCAN then separates the remaining points into individual column instances.
For each instance, the horizontal footprint is initialized using a minimum-area rectangle~\citep{freeman1975rectangle} and refined inward using 1\,cm-bin histograms along its two principal axes.
Candidates are rejected if either side is shorter than 0.25\,m, both sides exceed 1\,m, or the aspect ratio lies outside [0.5, 2].
The retained rectangles determine the footprints and dimensions of the corresponding parametric column primitives.

\paragraph{Stairs.}
Stair points are grouped using DBSCAN with a 1\,m neighborhood.
When a reconstructed wall divides a cluster, the corresponding points are further separated according to the wall axis to avoid merging distinct stair structures.
A minimum-area horizontal bounding rectangle estimates the dominant stair orientation.
We then analyze the vertical distribution using 1\,cm elevation bins, where histogram peaks identify candidate landings and peaks separated by less than 0.2\,m are merged.
Points between consecutive landings form stair flights, from which step counts and tread depths are estimated using a nominal 0.17\,m riser.
The resulting primitive therefore captures both the horizontal footprint and ascent structure of each staircase.

\paragraph{Doors.}
Door points are grouped into candidate instances using DBSCAN with a 0.5\,m neighborhood and at least ten points per cluster.
RANSAC-based fitting is then used to retain approximately vertical candidates with thickness in [0, 1]\,m, height at least 1.8\,m, and width at least 0.3\,m.
Because doors are hosted by walls rather than independent architectural structures, their geometry is subsequently associated with the recovered wall layout.
Wall points within 0.8\,m of reconstructed walls are reassociated, and each door is assigned to the candidate wall whose axis is closest to its center among walls with sufficiently parallel normals.
This host-wall association converts the fitted geometry into a structurally meaningful component.

\paragraph{Curtain walls.}
Unlike ordinary wall primitives, curtain walls are represented as glazed sections embedded within the recovered wall structure.
We therefore use predicted curtain-wall points to localize the corresponding intervals along existing wall axes rather than independently fitting new wall geometry.
Each curtain-wall point is assigned to the nearest reconstructed wall within 0.6\,m and projected onto its horizontal axis.
The wall axis is divided into 0.1\,m bins, and occupied bins are grouped into contiguous intervals, with gaps no larger than 0.3\,m merged.
Intervals at least 0.3\,m long and supported by at least twelve points are retained and extended by 0.05\,m at both ends.
These intervals determine the portions of the reconstructed wall structure that should later be represented as glazed elements.

After these category-specific modeling steps, the point-wise semantic predictions have been converted into a collection of explicit architectural primitives.
Nevertheless, independently estimated components may still contain small junction gaps or inconsistent structural relationships.
We therefore further refine their topology and organize them into a coherent IFC representation.

\subsection{Structural Refinement and IFC Generation}
\label{sec:structural_refinement}

The estimated primitives provide explicit component geometry but do not by themselves guarantee floor-level structural consistency.
In particular, independently estimated walls may terminate near one another without forming valid L- or T-junctions, while hosted elements must be associated with their corresponding structural components.
We therefore refine inter-component geometry and explicitly encode architectural relationships before IFC export.

\paragraph{Wall-junction refinement.}
We optimize horizontal wall-axis endpoints to close small gaps between nearby L- and T-junctions.
Let $P_i$ denote the rectangular footprint of wall $i$ and $\mathcal{V}_i$ its corners, constructed using fixed half-thickness offsets along the initial wall normal.
For each corner $\mathbf{v}$, we measure its distance to the nearest boundary of another wall:
\begin{equation}
    \begin{split}
        L_{\mathrm{connect}}
        &= \textstyle\sum_{i=1}^{N}\sum_{\mathbf{v}\in\mathcal{V}_i}
        \mathbf{1}[d_i(\mathbf{v})<\tau]\,d_i(\mathbf{v}), \\
        d_i(\mathbf{v})
        &= \textstyle\min_{j\ne i}\operatorname{dist}
        (\mathbf{v},\partial P_j),
        \label{eq:wall_connectivity}
    \end{split}
\end{equation}
where $\tau = \text{0.2\,m}$ restricts optimization to nearby candidate junctions.
The threshold mask is treated as non-differentiable, while gradients propagate through the selected source corners and target boundaries.
During optimization, wall thicknesses, heights, and base elevations remain fixed, and only the horizontal endpoint geometry is adjusted.
The adjacency candidates recorded during wall modeling provide the structural context for this refinement.
This procedure closes small junction gaps without changing the previously estimated wall dimensions.

\paragraph{Structural relationships.}
After geometric refinement, we organize the estimated primitives according to their architectural relationships.
Wall endpoints encode wall--wall connectivity, while doors are associated with their corresponding host walls.
Curtain-wall intervals are represented relative to their host-wall axes, and stair primitives retain their estimated orientation and ascent direction.
These relationships transform a collection of independently fitted shapes into a coherent architectural structure in which both component geometry and inter-component dependencies are explicitly represented.

\paragraph{Parametric IFC generation.}
Finally, the refined geometry and structural relationships are converted into parametric IFC elements.
Each component is represented by explicit geometric attributes together with inter-element references where applicable.
Walls are parameterized by their endpoints, thickness, height, and adjacent-wall relationships; doors store their host-wall associations and geometric extents; columns and stairs encode their dimensions and orientations; and curtain walls are represented as intervals along their host-wall axes.
During IFC export, the corresponding solid-wall sections identified as curtain walls are replaced by glass panels and frames.
The final representation therefore contains not only component geometry but also the topology and host relationships required for an editable architectural model.
This completes the transformation from a cluttered whole-floor point cloud to a structured IFC representation, whose reconstruction quality is evaluated below.

\subsection{Experiments}
\label{sec:scan_to_cad_experiments}

\paragraph{Setup and metrics.}
We evaluate reconstruction on the \methodname{} test set and CV4AEC 2024~\citep{cv4aec2024}.
We use 69 \methodname{} floors for training and 12 held-out floors for evaluation; CV4AEC 2024 is evaluated without dataset-specific adaptation.
We report 3D IoU and F1 scores at distance thresholds of 5, 10, and 20\,cm.
Both semantic parsing stages use Sonata~\citep{wu2025sonata}.
Training details are given in Appendix~\ref{app:scan-to-cad-training}.

\paragraph{Results.}
We compare SpatialLM, SceneScript, Scan-to-BIM, and MultiFloor3D on both datasets~\citep{mao2025spatiallm,avetisyan2024scenescript,campagnolo2023,bieri2025houselayout3d}.
We follow their official implementations and use the same whole-floor window partitioning and overlap settings whenever applicable.
Table~\ref{tab:ifc_metrics} reports the quantitative results, and Figure~\ref{fig:ifc-reconstruction-comparison} compares the reconstructed models.
Our pipeline achieves the highest scores across all four metrics on both datasets, reaching 65.8\% 3D IoU and 81.2\% F1@20cm on \methodname{}.
Scan-to-BIM and MultiFloor3D outperform SpatialLM and SceneScript, but remain below our pipeline.
On CV4AEC 2024, our model achieves 55.4\% 3D IoU and 76.5\% F1@20cm without adaptation, indicating transfer to external scans while leaving room for improvement.

\FloatBarrier
\section{3D Scene Understanding}
\label{sec:scene_understanding}

To assess the need for \methodname{} in large-scale 3D scene understanding, we set up experiments on semantic and instance segmentation and floorplan estimation, comparing models trained with and without our dataset.
Semantic and instance segmentation are evaluated on the \methodname{} test set and CV4AEC 2024~\citep{cv4aec2024}, using the split in Section~\ref{sec:scan_to_cad_experiments} and no target-dataset fine-tuning on CV4AEC 2024.
Floorplan estimation is evaluated only on \methodname{}, given the limited availability of real whole-floor benchmarks with paired floorplan annotations~\citep{cv4aec2024}.

\begin{table}[!htbp]
  \centering
  \caption{Semantic segmentation results.}
  \label{tab:semantic_segmentation}
  \fontsize{8}{8.8}\selectfont
  \setlength{\tabcolsep}{0.6pt}
  \renewcommand{\arraystretch}{1.00}
  \setlength{\aboverulesep}{0.7pt}
  \setlength{\belowrulesep}{0.7pt}
  \begin{tabular*}{\linewidth}{@{\extracolsep{\fill}}lllccc@{}}
  \toprule
  Dataset & Method & Training data & mIoU$\uparrow$ & mAcc$\uparrow$ & allAcc$\uparrow$ \\
  \midrule
  \multirow{6}{*}{\makecell[c]{\textbf{\methodname{}}\\\textbf{test}}} & \multirow{3}{*}{\makecell[l]{\textbf{PTv3}\\\citep{wu2024ptv3}}} & ScanNet & 5.1 & 7.2 & 8.7 \\
   &  & ScanNet + Matterport3D & 13.6 & 15.2 & 20.1 \\
   &  & ScanNet + \textbf{\methodname{}} & 76.4 & 85.1 & 90.5 \\
  \cmidrule(l){2-6}
   & \multirow{3}{*}{\makecell[l]{\textbf{Sonata +}\\\textbf{PTv3 Dec.}\\\citep{wu2025sonata,wu2024ptv3}}} & ScanNet & 37.3 & 40.8 & 42.5 \\
   &  & ScanNet + Matterport3D & 42.0 & 45.7 & 49.6 \\
   &  & ScanNet + \textbf{\methodname{}} & \textbf{79.2} & \textbf{88.1} & \textbf{91.9} \\
  \midrule
  \multirow{6}{*}{\makecell[c]{\textbf{CV4AEC}\\\textbf{2024}}} & \multirow{3}{*}{\makecell[l]{\textbf{PTv3}\\\citep{wu2024ptv3}}} & ScanNet & 5.4 & 9.5 & 11.8 \\
   &  & ScanNet + Matterport3D & 12.7 & 14.1 & 17.3 \\
   &  & ScanNet + \textbf{\methodname{}} & 50.9 & 55.6 & 69.7 \\
  \cmidrule(l){2-6}
   & \multirow{3}{*}{\makecell[l]{\textbf{Sonata +}\\\textbf{PTv3 Dec.}\\\citep{wu2025sonata,wu2024ptv3}}} & ScanNet & 36.5 & 41.3 & 53.6 \\
   &  & ScanNet + Matterport3D & 45.2 & 47.4 & 51.0 \\
   &  & ScanNet + \textbf{\methodname{}} & \textbf{72.1} & \textbf{76.5} & \textbf{81.1} \\
  \bottomrule
  \end{tabular*}
\end{table}

\begin{table}[!htbp]
  \centering
  \caption{Instance segmentation results.}
  \label{tab:instance_segmentation}
  \fontsize{8}{8.8}\selectfont
  \setlength{\tabcolsep}{0.6pt}
  \renewcommand{\arraystretch}{1.00}
  \setlength{\aboverulesep}{0.7pt}
  \setlength{\belowrulesep}{0.7pt}
  \begin{tabular*}{\linewidth}{@{\extracolsep{\fill}}lllccc@{}}
  \toprule
  Dataset & Method & Training data & mAP$\uparrow$ & AP$_{50}\uparrow$ & AP$_{25}\uparrow$ \\
  \midrule
  \multirow{6}{*}{\makecell[c]{\textbf{\methodname{}}\\\textbf{test}}} & \multirow{3}{*}{\makecell[l]{\textbf{PTv3}\\\citep{wu2024ptv3}}} & ScanNet & 3.2 & 5.3 & 7.5 \\
   &  & ScanNet + Matterport3D & 12.1 & 15.7 & 24.6 \\
   &  & ScanNet + \textbf{\methodname{}} & 41.2 & 49.8 & 58.4 \\
  \cmidrule(l){2-6}
   & \multirow{3}{*}{\makecell[l]{\textbf{Sonata +}\\\textbf{Dec.}\\\citep{wu2025sonata}}} & ScanNet & 22.4 & 29.6 & 33.8 \\
   &  & ScanNet + Matterport3D & 35.8 & 42.7 & 55.0 \\
   &  & ScanNet + \textbf{\methodname{}} & \textbf{65.0} & \textbf{76.7} & \textbf{85.8} \\
  \midrule
  \multirow{6}{*}{\makecell[c]{\textbf{CV4AEC}\\\textbf{2024}}} & \multirow{3}{*}{\makecell[l]{\textbf{PTv3}\\\citep{wu2024ptv3}}} & ScanNet & 4.3 & 6.1 & 8.9 \\
   &  & ScanNet + Matterport3D & 10.5 & 12.4 & 21.2 \\
   &  & ScanNet + \textbf{\methodname{}} & 25.4 & 31.2 & 39.1 \\
  \cmidrule(l){2-6}
   & \multirow{3}{*}{\makecell[l]{\textbf{Sonata +}\\\textbf{Dec.}\\\citep{wu2025sonata}}} & ScanNet & 24.1 & 32.5 & 40.3 \\
   &  & ScanNet + Matterport3D & 34.2 & 39.4 & 46.0 \\
   &  & ScanNet + \textbf{\methodname{}} & \textbf{57.4} & \textbf{63.9} & \textbf{71.8} \\
  \bottomrule
  \end{tabular*}
\end{table}

\begin{figure*}[t]
    \centering
    \includegraphics[trim=0bp 1bp 0bp 9bp,clip,width=\textwidth,height=0.25\textheight,keepaspectratio]{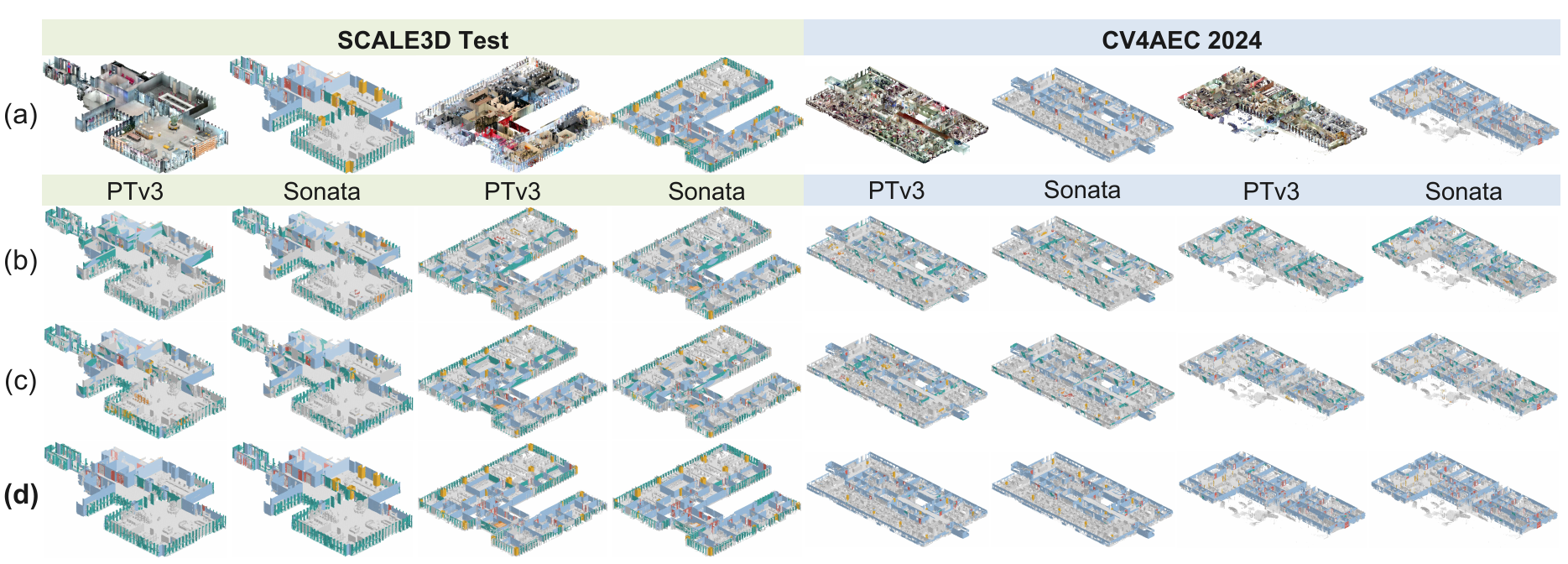}
    \caption{Semantic segmentation comparisons (Table~\ref{tab:semantic_segmentation}): (a) point clouds and ground truth; training on (b) ScanNet, (c) ScanNet + Matterport3D, and \textbf{(d) ScanNet + \methodname{}}. Adding \methodname{} improves the continuity of predicted walls.}
    \label{fig:chapter4-semantic-comparison}
\end{figure*}

\begin{table}[!htbp]
  \centering
  \caption{Floorplan estimation results.}
  \label{tab:room_reconstruction}
  \fontsize{8}{8.8}\selectfont
  \setlength{\tabcolsep}{1.0pt}
  \renewcommand{\arraystretch}{1.00}
  \setlength{\aboverulesep}{0.7pt}
  \setlength{\belowrulesep}{0.7pt}
  \begin{tabular*}{\linewidth}{@{\extracolsep{\fill}}llccc@{}}
  \toprule
  Method & Training data & \makecell{Room\\F1$\uparrow$} & \makecell{Corner\\F1$\uparrow$} & \makecell{Angle\\F1$\uparrow$} \\
  \midrule
  \multirow{2}{*}{\makecell[l]{\textbf{RoomFormer}\\\citep{yue2023roomformer}}} & Structured3D & 45.2 & 59.6 & 51.7 \\
   & Structured3D + \textbf{\methodname{}} & \textbf{85.3} & \textbf{75.1} & \textbf{72.6} \\
  \midrule
  \multirow{2}{*}{\makecell[l]{\textbf{Raster2Seq}\\\citep{phung2026raster2seq}}} & Structured3D & 30.4 & 28.5 & 22.8 \\
   & Structured3D + \textbf{\methodname{}} & \textbf{88.1} & \textbf{79.4} & \textbf{72.5} \\
  \bottomrule
  \end{tabular*}
\end{table}

\begin{figure}[!htbp]
    \centering
    \includegraphics[trim=0bp 4bp 0bp 5bp,clip,width=\linewidth,keepaspectratio]{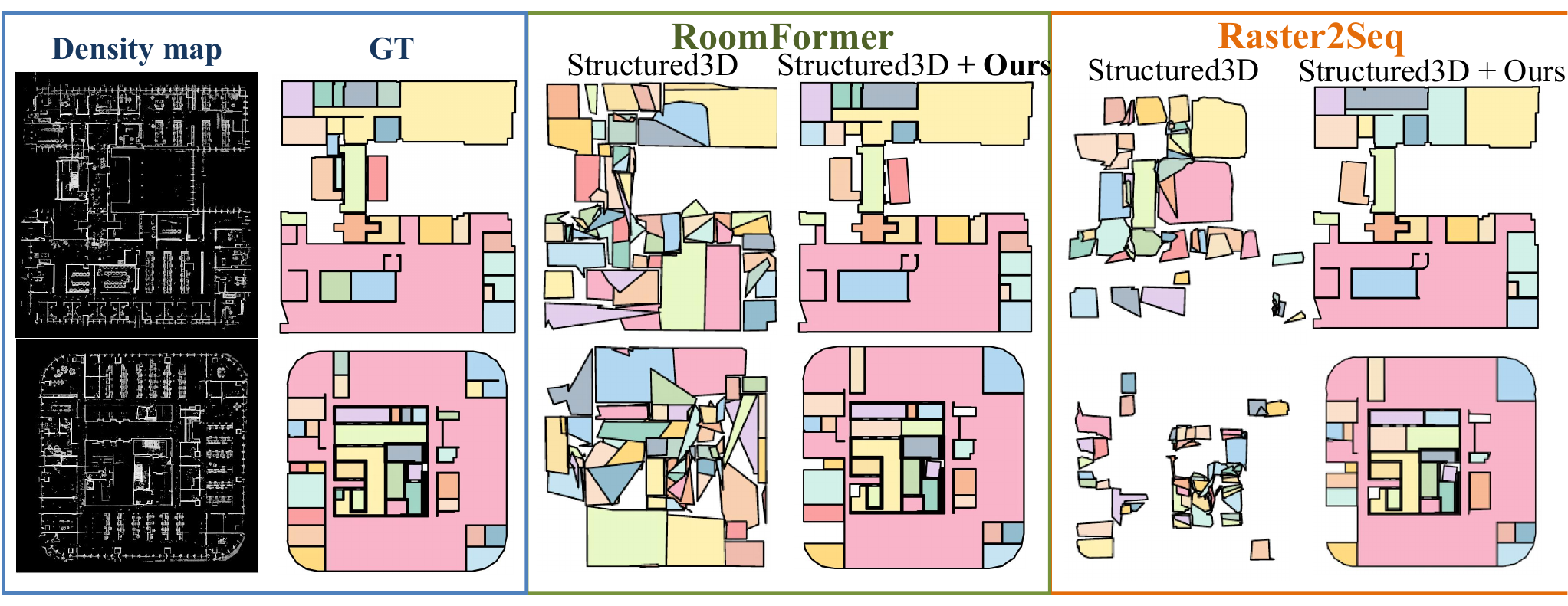}
    \caption{Floorplan estimation comparisons. Adding \methodname{} yields more complete room layouts.}
    \label{fig:floorplan-roomformer}
\end{figure}

\paragraph{Setup.}
For semantic and instance segmentation, we evaluate PTv3 and Sonata with task-specific decoders~\citep{wu2024ptv3,wu2025sonata}.
Training uses ScanNet alone, ScanNet + Matterport3D, or ScanNet + \methodname{}~\citep{dai2017scannet,chang2017matterport3d}.
We use Point Prompt Training (PPT)~\citep{wu2024ppt} for joint training across datasets.
We use 69 \methodname{} floors for training and 12 held-out floors for evaluation.
Both tasks are evaluated on the \methodname{} test set and CV4AEC 2024~\citep{cv4aec2024}, without fine-tuning on CV4AEC 2024.
Implementation details are given in Appendix~\ref{app:segmentation-implementation}.

For floorplan estimation, we compare RoomFormer and Raster2Seq, trained on Structured3D or Structured3D + \methodname{}~\citep{yue2023roomformer,phung2026raster2seq,zheng2020structured3d}.
Both settings are evaluated on the \methodname{} test set using its IFC-derived floorplan annotations.
Implementation details are given in Appendix~\ref{app:floorplan-implementation}.

\paragraph{Results.}

Tables~\ref{tab:semantic_segmentation},~\ref{tab:instance_segmentation}, and~\ref{tab:room_reconstruction} show that including \methodname{} yields larger segmentation gains than adding Matterport3D to ScanNet, and improves floorplan estimation over training on Structured3D alone.
It also improves zero-shot generalization to CV4AEC 2024 for both segmentation tasks.
Qualitative comparisons (Figures~\ref{fig:chapter4-semantic-comparison} and~\ref{fig:floorplan-roomformer}) further show only minor visual improvements from Matterport3D and fragmented floorplan predictions from Structured3D-only training.
Including \methodname{} markedly improves the continuity of long walls and the recovery of large rooms.

\section{Limitations and Conclusion}
\label{sec:limitations_conclusion}

Our annotations focus on architectural elements, leaving foreground objects unmodeled.
Future extensions should cover larger scenes, more floors, and a wider range of building functions.
Efficient model architectures tailored to large 3D scenes are also needed to preserve local detail and global structure.
We present \methodname{}, which pairs real whole-floor scans with aligned IFC models for architectural reconstruction and 3D scene understanding.
Our benchmarks highlight the value of whole-floor training data and provide a basis for further research on large-scale scene understanding and generation.

\section*{LLM Usage Statement}

In this work, we used Claude for coding assistance.
The authors independently formulated the research motivation, designed the experiments, and analyzed and interpreted the experimental results.
Our dataset and benchmark evaluation are based on real scans and their annotations.
We did not use generative AI to synthesize data for our dataset construction pipeline or benchmarks.

We also used GPT for writing assistance, including language polishing, grammar correction, and reference formatting.
All AI-assisted code and text were reviewed by the authors.
We take responsibility for the final content of this work, including its code, text, claims, and results.

{
    \small
    \bibliographystyle{ieeenat_fullname}
    \bibliography{main}

@String(CVPR= {IEEE Conf. Comput. Vis. Pattern Recog.})

@String(ICCV= {Int. Conf. Comput. Vis.})

@String(ECCV= {Eur. Conf. Comput. Vis.})

@String(ICIP = {IEEE Int. Conf. Image Process.})

@String(AAAI = {AAAI})

@String(CVPR  = {CVPR})

@String(ICCV  = {ICCV})

@String(ECCV  = {ECCV})

@String(ICIP  = {ICIP})

@inproceedings{dai2017scannet,
  author = {Angela Dai and Angel X. Chang and Manolis Savva and Maciej Halber and Thomas Funkhouser and Matthias Nie{\ss}ner},
  title = {{ScanNet}: Richly-Annotated {3D} Reconstructions of Indoor Scenes},
  booktitle = {IEEE Conference on Computer Vision and Pattern Recognition (CVPR)},
  year = {2017},
  doi = {10.1109/cvpr.2017.261},
  url = {https://arxiv.org/abs/1702.04405}
}

@inproceedings{armeni2016s3dis,
  author = {Iro Armeni and Ozan Sener and Amir R. Zamir and Helen Jiang and Ioannis Brilakis and Martin Fischer and Silvio Savarese},
  title = {{3D} Semantic Parsing of Large-Scale Indoor Spaces},
  booktitle = {IEEE Conference on Computer Vision and Pattern Recognition (CVPR)},
  year = {2016},
  doi = {10.1109/cvpr.2016.170},
  url = {https://cvgl.stanford.edu/papers/iro_cvpr16.pdf}
}

@inproceedings{chang2017matterport3d,
  author = {Angel Chang and Angela Dai and Thomas Funkhouser and Maciej Halber and Matthias Nie{\ss}ner and Manolis Savva and Shuran Song and Andy Zeng and Yinda Zhang},
  title = {{Matterport3D}: Learning from {RGB-D} Data in Indoor Environments},
  booktitle = {IEEE International Conference on 3D Vision (3DV)},
  year = {2017},
  doi = {10.1109/3dv.2017.00081},
  url = {https://arxiv.org/abs/1709.06158}
}

@inproceedings{yeshwanth2023scannetpp,
  author = {Chandan Yeshwanth and Yueh-Cheng Liu and Matthias Nie{\ss}ner and Angela Dai},
  title = {{ScanNet++}: A High-Fidelity Dataset of {3D} Indoor Scenes},
  booktitle = {IEEE/CVF International Conference on Computer Vision (ICCV)},
  year = {2023},
  doi = {10.1109/iccv51070.2023.00008},
  url = {https://arxiv.org/abs/2308.11417}
}

@inproceedings{zheng2020structured3d,
  author = {Jia Zheng and Junfei Zhang and Jing Li and Rui Tang and Shenghua Gao and Zihan Zhou},
  title = {{Structured3D}: A Large Photo-realistic Dataset for Structured {3D} Modeling},
  booktitle = {European Conference on Computer Vision (ECCV)},
  year = {2020},
  doi = {10.1007/978-3-030-58545-7_30},
  url = {https://arxiv.org/abs/1908.00222}
}

@inproceedings{liu2024lasa,
  author = {Haolin Liu and Chongjie Ye and Yinyu Nie and Yingfan He and Xiaoguang Han},
  title = {{LASA}: Instance Reconstruction from Real Scans using A Large-scale Aligned Shape Annotation Dataset},
  booktitle = {IEEE/CVF Conference on Computer Vision and Pattern Recognition (CVPR)},
  year = {2024},
  doi = {10.1109/cvpr52733.2024.01933},
  url = {https://arxiv.org/abs/2312.12418}
}

@article{liu2025bimnet,
  author = {Yudong Liu and Han Huang and Ge Gao and Ziyi Ke and Shengtao Li and Ming Gu},
  title = {Dataset and benchmark for as-built {BIM} reconstruction from real-world point cloud},
  journal = {Automation in Construction},
  year = {2025},
  volume = {173},
  pages = {106096},
  doi = {10.1016/j.autcon.2025.106096},
  url = {https://www.sciencedirect.com/science/article/pii/S0926580525001360}
}

@inproceedings{yue2023roomformer,
  title = {Connecting the Dots: Floorplan Reconstruction Using Two-Level Queries},
  author = {Yue, Yuanwen and Kontogianni, Theodora and Schindler, Konrad and Engelmann, Francis},
  booktitle = {Proceedings of the IEEE/CVF Conference on Computer Vision and Pattern Recognition},
  year = {2023},
  doi = {10.1109/cvpr52729.2023.00088},
  url = {https://ywyue.github.io/RoomFormer/}
}

@inproceedings{liu2024polyroom,
  title = {{PolyRoom}: Room-aware Transformer for Floorplan Reconstruction},
  author = {Liu, Yuzhou and Zhu, Lingjie and Ma, Xiaodong and Ye, Hanqiao and Gao, Xiang and Zheng, Xianwei and Shen, Shuhan},
  booktitle = {European Conference on Computer Vision},
  year = {2024},
  doi = {10.1007/978-3-031-72973-7_19},
  url = {https://arxiv.org/abs/2407.10439}
}

@inproceedings{avetisyan2024scenescript,
  title = {{SceneScript}: Reconstructing Scenes With An Autoregressive Structured Language Model},
  author = {Avetisyan, Armen and Xie, Christopher and Howard-Jenkins, Henry and Yang, Tsun-Yi and Aroudj, Samir and Patra, Suvam and Zhang, Fuyang and Frost, Duncan and Holland, Luke and Orme, Campbell and Engel, Jakob and Miller, Edward and Newcombe, Richard and Balntas, Vasileios},
  booktitle = {European Conference on Computer Vision},
  year = {2024},
  doi = {10.1007/978-3-031-73030-6_14},
  url = {https://arxiv.org/abs/2403.13064}
}

@inproceedings{mao2025spatiallm,
  title = {{SpatialLM}: Training Large Language Models for Structured Indoor Modeling},
  author = {Mao, Yongsen and Zhong, Junhao and Fang, Chuan and Zheng, Jia and Tang, Rui and Zhu, Hao and Tan, Ping and Zhou, Zihan},
  year = {2025},
  doi = {10.52202/085713-1504},
  booktitle = {Advances in Neural Information Processing Systems},
  url = {https://papers.nips.cc/paper_files/paper/2025/hash/40223e204a9e18dd8b01d7d11ea97939-Abstract-Conference.html}
}

@inproceedings{chamseddine2026bimstruct3d,
  title = {{BIMStruct3D}: A Fully Automated Hybrid Learning {Scan-to-BIM} Pipeline with Integrated Topology Refinement},
  author = {Chamseddine, Mahdi and Kaufmann, Fabian and Schellen, Marius and Glock, Christian and Stricker, Didier and Rambach, Jason},
  year = {2026},
  doi = {10.35490/ec3.2026.197},
  booktitle = {European Conference on Computing in Construction (EC3)},
  url = {https://arxiv.org/abs/2604.24311}
}

@article{ochmann2019volumetric,
  title = {Automatic reconstruction of fully volumetric {3D} building models from oriented point clouds},
  author = {Ochmann, Sebastian and Vock, Richard and Klein, Reinhard},
  journal = {ISPRS Journal of Photogrammetry and Remote Sensing},
  volume = {151},
  pages = {251--262},
  year = {2019},
  doi = {10.1016/j.isprsjprs.2019.03.017},
  url = {https://arxiv.org/abs/1907.00631}
}

@inproceedings{qi2017pointnetpp,
  author = {Qi, Charles R. and Yi, Li and Su, Hao and Guibas, Leonidas J.},
  title = {{PointNet++}: Deep Hierarchical Feature Learning on Point Sets in a Metric Space},
  booktitle = {Advances in Neural Information Processing Systems},
  year = {2017},
  url = {https://arxiv.org/abs/1706.02413}
}

@inproceedings{choy2019minkowski,
  author = {Choy, Christopher and Gwak, JunYoung and Savarese, Silvio},
  title = {{4D} Spatio-Temporal ConvNets: Minkowski Convolutional Neural Networks},
  booktitle = {Proceedings of the IEEE/CVF Conference on Computer Vision and Pattern Recognition},
  year = {2019},
  doi = {10.1109/cvpr.2019.00319},
  url = {https://arxiv.org/abs/1904.08755}
}

@inproceedings{wu2024ptv3,
  author = {Wu, Xiaoyang and Jiang, Li and Wang, Peng-Shuai and Liu, Zhijian and Liu, Xihui and Qiao, Yu and Ouyang, Wanli and He, Tong and Zhao, Hengshuang},
  title = {{Point Transformer V3}: Simpler, Faster, Stronger},
  booktitle = {Proceedings of the IEEE/CVF Conference on Computer Vision and Pattern Recognition},
  year = {2024},
  doi = {10.1109/cvpr52733.2024.00463},
  url = {https://arxiv.org/abs/2312.10035}
}

@inproceedings{yue2026litept,
  author    = {Yue, Yuanwen and Robert, Damien and Wang, Jianyuan and Hong, Sunghwan and Wegner, Jan Dirk and Rupprecht, Christian and Schindler, Konrad},
  title     = {{LitePT}: Lighter Yet Stronger Point Transformer},
  booktitle = {Proceedings of the IEEE/CVF Conference on Computer Vision and Pattern Recognition},
  year      = {2026},
  url       = {https://arxiv.org/abs/2512.13689}
}

@inproceedings{xie2020pointcontrast,
  author = {Xie, Saining and Gu, Jiatao and Guo, Demi and Qi, Charles R. and Guibas, Leonidas J. and Litany, Or},
  title = {{PointContrast}: Unsupervised Pre-training for {3D} Point Cloud Understanding},
  booktitle = {European Conference on Computer Vision},
  year = {2020},
  doi = {10.1007/978-3-030-58580-8_34},
  url = {https://arxiv.org/abs/2007.10985}
}

@inproceedings{wu2024ppt,
  author    = {Wu, Xiaoyang and Tian, Zhuotao and Wen, Xin and Peng, Bohao and Liu, Xihui and Yu, Kaicheng and Zhao, Hengshuang},
  title     = {Towards Large-scale {3D} Representation Learning with Multi-dataset Point Prompt Training},
  booktitle = {Proceedings of the IEEE/CVF Conference on Computer Vision and Pattern Recognition (CVPR)},
  year      = {2024},
  doi = {10.1109/cvpr52733.2024.01849},
  url       = {https://arxiv.org/abs/2308.09718}
}

@inproceedings{wu2025sonata,
  author    = {Wu, Xiaoyang and DeTone, Daniel and Frost, Duncan and Shen, Tianwei and Xie, Chris and Yang, Nan and Engel, Jakob and Newcombe, Richard and Zhao, Hengshuang and Straub, Julian},
  title     = {{Sonata}: Self-Supervised Learning of Reliable Point Representations},
  booktitle = {Proceedings of the IEEE/CVF Conference on Computer Vision and Pattern Recognition (CVPR)},
  year      = {2025},
  doi = {10.1109/cvpr52734.2025.02067},
  url       = {https://arxiv.org/abs/2503.16429}
}

@inproceedings{zhang2025concerto,
  author    = {Zhang, Yujia and Wu, Xiaoyang and Lao, Yixing and Wang, Chengyao and Tian, Zhuotao and Wang, Naiyan and Zhao, Hengshuang},
  title     = {{Concerto}: Joint {2D-3D} Self-Supervised Learning Emerges Spatial Representations},
  booktitle = {Advances in Neural Information Processing Systems},
  year      = {2025},
  url       = {https://arxiv.org/abs/2510.23607}
}

@inproceedings{zhang2026utonia,
  author    = {Zhang, Yujia and Wu, Xiaoyang and Yang, Yunhan and Fan, Xianzhe and Li, Han and Zhang, Yuechen and Huang, Zehao and Wang, Naiyan and Zhao, Hengshuang},
  title     = {{Utonia}: Toward One Encoder for All Point Clouds},
  booktitle = {Proceedings of the 43rd International Conference on Machine Learning},
  year      = {2026},
  url       = {https://arxiv.org/abs/2603.03283}
}

@inproceedings{hu2022lora,
  author    = {Hu, Edward J. and Shen, Yelong and Wallis, Phillip and Allen-Zhu, Zeyuan and Li, Yuanzhi and Wang, Shean and Wang, Lu and Chen, Weizhu},
  title     = {{LoRA}: Low-Rank Adaptation of Large Language Models},
  booktitle = {International Conference on Learning Representations},
  year      = {2022},
  url       = {https://openreview.net/forum?id=nZeVKeeFYf9}
}

@inproceedings{jiang2020pointgroup,
  author    = {Jiang, Li and Zhao, Hengshuang and Shi, Shaoshuai and Liu, Shu and Fu, Chi-Wing and Jia, Jiaya},
  title     = {{PointGroup}: Dual-Set Point Grouping for {3D} Instance Segmentation},
  booktitle = {Proceedings of the IEEE/CVF Conference on Computer Vision and Pattern Recognition (CVPR)},
  year      = {2020},
  doi = {10.1109/cvpr42600.2020.00492},
  url       = {https://arxiv.org/abs/2004.01658}
}

@inproceedings{bieri2025houselayout3d,
  author    = {Bieri, Valentin and Rakotosaona, Marie-Julie and Tateno, Keisuke and Engelmann, Francis and Guibas, Leonidas},
  title     = {{HouseLayout3D}: A Benchmark and Training-Free Baseline for {3D} Layout Estimation in the Wild},
  booktitle = {Advances in Neural Information Processing Systems (Datasets and Benchmarks Track)},
  year      = {2025},
  url       = {https://arxiv.org/abs/2512.02450}
}

@inproceedings{campagnolo2023,
  author    = {Campagnolo, Devid and Camuffo, Elena and Michieli, Umberto and Borin, Paolo and Milani, Simone and Giordano, Andrea},
  title     = {Fully Automated {Scan-to-BIM} via Point Cloud Instance Segmentation},
  booktitle = {IEEE International Conference on Image Processing (ICIP)},
  year      = {2023},
  pages     = {291--295},
  doi       = {10.1109/ICIP49359.2023.10222064},
  url       = {https://www.research.unipd.it/handle/11577/3494468}
}

@inproceedings{phung2026raster2seq,
  author    = {Phung, Hao and Averbuch-Elor, Hadar},
  title     = {{Raster2Seq}: Polygon Sequence Generation for Floorplan Reconstruction},
  booktitle = {Special Interest Group on Computer Graphics and Interactive Techniques Conference Conference Papers},
  year      = {2026},
  doi = {10.1145/3799902.3811124},
  url       = {https://arxiv.org/abs/2602.09016}
}

@inproceedings{kolodiazhnyi2024oneformer3d,
  title     = {{OneFormer3D}: One Transformer for Unified Point Cloud Segmentation},
  author    = {Kolodiazhnyi, Maxim and Vorontsova, Anna and Konushin, Anton and Rukhovich, Danila},
  booktitle = {Proceedings of the IEEE/CVF Conference on Computer Vision and Pattern Recognition (CVPR)},
  pages     = {20943--20953},
  year      = {2024},
  doi       = {10.1109/CVPR52733.2024.01979},
  url       = {https://openaccess.thecvf.com/content/CVPR2024/html/Kolodiazhnyi_OneFormer3D_One_Transformer_for_Unified_Point_Cloud_Segmentation_CVPR_2024_paper.html}
}

@article{yao2026lassm,
  title   = {{LaSSM}: Efficient Semantic-Spatial Query Decoding via Local Aggregation and State Space Models for {3D} Instance Segmentation},
  author  = {Yao, Lei and Wang, Yi and Cui, Yawen and Liu, Moyun and Chau, Lap-Pui},
  journal = {IEEE Transactions on Circuits and Systems for Video Technology},
  volume  = {36},
  number  = {6},
  pages   = {7513--7525},
  year    = {2026},
  doi     = {10.1109/TCSVT.2026.3664837},
  url     = {https://arxiv.org/abs/2602.11007}
}

@inproceedings{lu2025relation3d,
  title     = {{Relation3D}: Enhancing Relation Modeling for Point Cloud Instance Segmentation},
  author    = {Lu, Jiahao and Deng, Jiacheng},
  booktitle = {Proceedings of the IEEE/CVF Conference on Computer Vision and Pattern Recognition (CVPR)},
  pages     = {8889--8899},
  year      = {2025},
  doi       = {10.1109/CVPR52734.2025.00831},
  url       = {https://openaccess.thecvf.com/content/CVPR2025/html/Lu_Relation3D__Enhancing_Relation_Modeling_for_Point_Cloud_Instance_Segmentation_CVPR_2025_paper.html}
}

@article{sun2025polygraph,
  author = {Sun, Qian and Fang, Chenrong and Liu, Shuang and Sun, Yidan and Shang, Yu and He, Ying},
  title = {{PolyGraph}: A Graph-Based Method for Floorplan Reconstruction From {3D} Scans},
  journal = {IEEE Transactions on Visualization and Computer Graphics},
  volume = {31},
  number = {10},
  pages = {7350--7362},
  year = {2025},
  doi = {10.1109/TVCG.2025.3544769},
  url = {https://doi.org/10.1109/TVCG.2025.3544769}
}

@inproceedings{baruch2021arkitscenes,
  author = {Baruch, Gilad and Chen, Zhuoyuan and Dehghan, Afshin and Dimry, Tal and Feigin, Yuri and Fu, Peter and Gebauer, Thomas and Joffe, Brandon and Kurz, Daniel and Schwartz, Arik and Shulman, Elad},
  title = {{ARKitScenes}: A Diverse Real-World Dataset for {3D} Indoor Scene Understanding Using Mobile {RGB-D} Data},
  booktitle = {Neural Information Processing Systems Datasets and Benchmarks Track},
  year = {2021},
  url = {https://openreview.net/forum?id=tjZjv_qh_CE}
}

@article{besl1992icp,
  author = {Besl, Paul J. and McKay, Neil D.},
  title = {A Method for Registration of {3-D} Shapes},
  journal = {IEEE Transactions on Pattern Analysis and Machine Intelligence},
  volume = {14},
  number = {2},
  pages = {239--256},
  year = {1992},
  doi = {10.1109/34.121791},
  url = {https://doi.org/10.1109/34.121791}
}

@inproceedings{kingma2015adam,
  author = {Kingma, Diederik P. and Ba, Jimmy},
  title = {{Adam}: A Method for Stochastic Optimization},
  booktitle = {International Conference on Learning Representations},
  year = {2015},
  url = {https://arxiv.org/abs/1412.6980}
}

@article{jia2019tlsNetworkDesign,
  author = {Jia, Fengman and Lichti, Derek D.},
  title = {A Model-Based Design System for Terrestrial Laser Scanning Networks in Complex Sites},
  journal = {Remote Sensing},
  volume = {11},
  number = {15},
  pages = {1749},
  year = {2019},
  doi = {10.3390/rs11151749}
}

@article{dehbi2021indoorScanPlanning,
  author = {Dehbi, Y. and Leonhardt, J. and Oehrlein, J. and Haunert, J.-H.},
  title = {Optimal scan planning with enforced network connectivity for the acquisition of three-dimensional indoor models},
  journal = {ISPRS Journal of Photogrammetry and Remote Sensing},
  volume = {180},
  pages = {103--116},
  year = {2021},
  doi = {10.1016/j.isprsjprs.2021.07.013}
}

@misc{xgridsLixelL2Pro,
  author = {{XGRIDS}},
  title = {{Lixel L2 Pro User Manual}: Appendix---Specifications},
  year = {n.d.},
  howpublished = {Manufacturer documentation},
  url = {https://docs.xgrids.com/en-us/03-lingguang-l/01-lingguang-l2-pro/latest/07-appendix.html},
  note = {Accessed October 15, 2026}
}

@misc{xgridsLixelStudio,
  author = {{XGRIDS}},
  title = {{LixelStudio}},
  year = {n.d.},
  howpublished = {Software},
  url = {https://www.xgrids.com/lixelstudio},
  note = {Accessed September 22, 2026}
}

@misc{buildingsmartIFC,
  author = {{buildingSMART International}},
  title = {Industry Foundation Classes ({IFC})},
  year = {n.d.},
  url = {https://www.buildingsmart.org/standards/bsi-standards/industry-foundation-classes/},
  note = {Accessed September 22, 2026}
}

@misc{openai2026gpt6astra,
  author = {{OpenAI}},
  title  = {{GPT-6 Astra}: A New Generation of Intelligence},
  year   = {2026},
  url    = {https://openai.com/index/gpt-6-astra/},
  note   = {Accessed: 2026-09-23}
}

@misc{cv4aec2024,
  author       = {{Gradient Spaces}},
  title        = {{Scan-to-BIM Competition 2024}: Dataset and Evaluation Metrics},
  year         = {2024},
  howpublished = {{CV4AEC Workshop at CVPR 2024}, GitHub repository},
  url          = {https://github.com/GradientSpaces/cv4aec-challenge},
  note         = {Accessed September 24, 2026}
}

@article{pan2026agentbim,
  author        = {Pan, Yuandong and Wang, Mudan and Gao, Jiechao and Wang, Jie and Lepech, Michael D. and Brilakis, Ioannis},
  title         = {{LLM}-enabled multi-agent framework for automated {Scan-to-BIM} and {Scan-to-Graph} reconstruction},
  journal       = {Automation in Construction},
  volume        = {188},
  pages         = {107003},
  year          = {2026},
  doi           = {10.1016/j.autcon.2026.107003},
  url           = {https://doi.org/10.1016/j.autcon.2026.107003}
}

@misc{wang2026agent2bim,
  author        = {Wang, Boyu and Garc{\'i}a de Soto, Borja},
  title         = {{Agent2BIM}: A Systematic Evaluation of Reality-Capture Configurations and Prior Models for As-Built Modeling},
  year          = {2026},
  howpublished  = {arXiv preprint arXiv:2611.10644},
  url           = {https://arxiv.org/abs/2611.10644}
}

@article{fischler1981ransac,
  author  = {Fischler, Martin A. and Bolles, Robert C.},
  title   = {Random Sample Consensus: A Paradigm for Model Fitting with Applications to Image Analysis and Automated Cartography},
  journal = {Communications of the ACM},
  volume  = {24},
  number  = {6},
  pages   = {381--395},
  year    = {1981},
  doi     = {10.1145/358669.358692},
  url     = {https://doi.org/10.1145/358669.358692}
}

@inproceedings{ester1996dbscan,
  author    = {Ester, Martin and Kriegel, Hans-Peter and Sander, J{\"o}rg and Xu, Xiaowei},
  title     = {A Density-Based Algorithm for Discovering Clusters in Large Spatial Databases with Noise},
  booktitle = {Proceedings of the Second International Conference on Knowledge Discovery and Data Mining (KDD)},
  pages     = {226--231},
  year      = {1996},
  publisher = {AAAI Press},
  url       = {https://cdn.aaai.org/KDD/1996/KDD96-037.pdf}
}

@article{freeman1975rectangle,
  author  = {Freeman, H. and Shapira, R.},
  title   = {Determining the Minimum-Area Encasing Rectangle for an Arbitrary Closed Curve},
  journal = {Communications of the ACM},
  volume  = {18},
  number  = {7},
  pages   = {409--413},
  year    = {1975},
  doi     = {10.1145/360881.360919},
  url     = {https://doi.org/10.1145/360881.360919}
}

@misc{asprs2019las,
  author       = {{American Society for Photogrammetry and Remote Sensing}},
  title        = {{LAS} Specification 1.4---R15},
  year         = {2019},
  howpublished = {File format specification},
  url          = {https://github.com/ASPRSorg/LAS/tree/72a54a4ab79bdb94eeea7977be2859c41fc119f0/source}
}

@misc{autodeskRevit,
  author       = {{Autodesk}},
  title        = {{Revit}},
  year         = {n.d.},
  howpublished = {Software},
  url          = {https://www.autodesk.com/products/revit/overview},
  note         = {Accessed November 11, 2026}
}

@inproceedings{fan2017pointset,
  author    = {Fan, Haoqiang and Su, Hao and Guibas, Leonidas J.},
  title     = {A Point Set Generation Network for {3D} Object Reconstruction From a Single Image},
  booktitle = {Proceedings of the IEEE Conference on Computer Vision and Pattern Recognition (CVPR)},
  pages     = {605--613},
  year      = {2017},
  doi       = {10.1109/CVPR.2017.264},
  url       = {https://openaccess.thecvf.com/content_cvpr_2017/papers/Fan_A_Point_Set_CVPR_2017_paper.pdf}
}
}

\clearpage
\appendix
\setcounter{figure}{0}
\setcounter{table}{0}
\setcounter{equation}{0}
\renewcommand{\thefigure}{S\arabic{figure}}
\renewcommand{\thetable}{S\arabic{table}}
\renewcommand{\theequation}{S\arabic{equation}}
\renewcommand{\theHfigure}{supp.\arabic{figure}}
\renewcommand{\theHtable}{supp.\arabic{table}}
\renewcommand{\theHequation}{supp.\arabic{equation}}

\twocolumn[{%
    \pdfbookmark[0]{Supplementary Material}{supplementary-material}
    \begin{center}
        {\Large\bfseries Supplementary Material\par}
        \vspace{6pt}
    \end{center}
}]
\section{Additional Details of \methodname{} Construction}
\label{supp:dataset}
\label{app:dataset-construction}

\subsection{Acquisition Preparation and Processing Details}
\label{supp:acquisition}

\paragraph{Site access.}
Before scanning, we consult with property management and the relevant residents or business operators, explain the intended data use and plans for public release, and obtain permission to enter the site and acquire data.

\paragraph{Acquisition hardware.}
The Lixel L2 Pro provides a laser field of view of $360^\circ\times270^\circ$, a scanning range of $0.5$--$120\,\mathrm{m}$ for the configuration described here, and two 48-megapixel panoramic cameras~\citep{xgridsLixelL2Pro}.
The manufacturer specifies a relative root mean squared error (RMSE) of $2\,\mathrm{cm}$ in real time and $1\,\mathrm{cm}$ after post-processing for point separations below $100\,\mathrm{m}$.
These device specifications are separate from the dataset-level quality checks.

\paragraph{Registration-marker deployment.}
Numbered registration markers are distributed across the acquisition area before scanning.
We arrange the markers such that at least five remain visible within the scanner's field of view during movement.
Their placement adapts to room size and occlusion, avoiding approximately collinear configurations and varying the heights of wall-mounted markers~\citep{jia2019tlsNetworkDesign,dehbi2021indoorScanPlanning}.
We prioritize doorways, corridor junctions, and turns to maintain visibility from multiple viewpoints, and add markers where partitions or furniture obstruct visibility.
Across the dataset, the average marker density is approximately 15 markers per $100\,\mathrm{m}^2$.

\paragraph{Duplicate removal and release resolution.}
After registration, near-duplicate points within a $1\,\mathrm{mm}$ distance threshold are removed to reduce unnecessary redundancy.
This step precedes the colorization and final downsampling described in the main paper.
The $1\,\mathrm{mm}$ threshold controls duplicate removal; the final $5\,\mathrm{mm}$ resolution specifies the spatial sampling of the released point clouds.
Neither quantity is an estimate of registration accuracy or annotation error.

\subsection{Visual Quality-Control Criteria}
\label{supp:qc}

The visual inspections complement the matching-point root mean squared error (MP-RMSE) criterion defined in the main paper.
They examine local surface quality and floor-level coverage separately.

\paragraph{Sampling-quality inspection.}
We manually inspect individual architectural surfaces for excessive sparsity, fragmentation, residual noise, and poorly captured boundaries.
Particular attention is paid to walls, columns, doors, and other architectural components whose geometry may be degraded by occlusion or reflective materials.
For a poorly reconstructed region, panoramic images and site videos help distinguish actual surface appearance from insufficient scan quality.
This inspection concerns the usability of the observed surfaces for architectural modeling.

\paragraph{Scene-completeness inspection.}
We cross-check the floor-level scan against available building layouts, acquisition records, panoramic images, and site videos.
The inspection identifies missing rooms, corridor segments, and open areas, as well as disconnected transitions between otherwise well-scanned regions.
Doorways, corridor junctions, and turns receive particular attention because missing observations there can interrupt the connection between adjacent spaces.

Passing the MP-RMSE criterion does not override a failed sampling-quality or completeness inspection.
The refinement, reprocessing, and reacquisition actions described in the main paper address these different failure modes before annotation.

\subsection{Annotation Review and Scan--Model Verification}
\label{supp:ifc_annotation}

\paragraph{Annotation review and refinement.}
We initially evaluated ten architectural modelers on a set of trial scenes.
Three experienced annotators were selected to perform subsequent model review and refinement.
The annotation cycle comprises initial modeling, expert review, scan--model verification, correction, and final acceptance.
Models that fail expert inspection or geometric verification are returned for manual correction and re-evaluated before acceptance.

\begin{figure*}[!t]
    \centering
    \includegraphics[width=\textwidth]
    {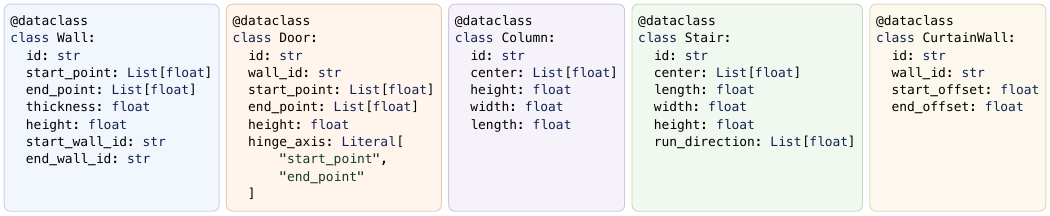}
    \caption{\textbf{Architectural component schemas used for structured scene descriptions.}
    Each constructor encodes component geometry together with relevant inter-element relationships.}
    \label{fig:reconstract_attributes}
\end{figure*}

\paragraph{Scan--model consistency verification.}
We assess agreement between each Industry Foundation Classes (IFC) model and the measured scan using uniformly sampled model-surface points.
Let $\widetilde{P}$ denote these samples, $Q$ the measured scan, and
\[
    d(\mathbf{p},Q)
    = \min_{\mathbf{q}\in Q}
      \lVert\mathbf{p}-\mathbf{q}\rVert_2.
\]
To restrict this diagnostic to surfaces supported by scan observations, we retain
\[
    P = \{\mathbf{p}\in\widetilde{P}:d(\mathbf{p},Q)\leq\tau\},
    \qquad \tau=5\,\mathrm{cm}.
\]

Using the nearest-neighbor matching underlying Chamfer distances~\citep{fan2017pointset}, we report the one-sided, unsquared model-to-scan mean
\begin{equation}
    \mathrm{Err}
    =
    \frac{1}{|P|}
    \sum_{\mathbf{p}\in P}
    d(\mathbf{p},Q).
    \label{eq:supp_annotation_chamfer}
\end{equation}
Distances are evaluated in the shared metric coordinate system of the scan and model.
The denominator counts only retained samples, so lower values indicate closer agreement on the supported model surfaces.
Samples beyond $\tau$ do not contribute to this mean, and the model-to-scan direction does not measure how much scanned geometry is represented by the model.
The statistic is therefore interpreted together with expert review.
The retention threshold defines the evaluated subset and does not provide an error bound for the complete IFC model.

\newpage

\paragraph{Structured scene descriptions.}
Figure~\ref{fig:reconstract_attributes} specifies the component schemas used for the constructor representation introduced in the main paper.
Geometric attributes describe component placement and shape, while inter-element references encode relationships such as wall connectivity and hosting.
Keeping these relationships alongside component geometry preserves information needed to describe connected architectural structures.

\subsection{Additional Dataset Statistics}
\label{supp:statistics}

By floor function, the dataset contains 26 commercial scenes, 40 office scenes, nine lobby scenes, five parking scenes, and one rooftop-garden scene.
The commercial category includes 19 shopping-mall scenes.
These categories describe the use of each scanned floor; floors within the same building can belong to different categories.
Figure~\ref{fig:instance_distribution} provides the architectural-category distribution.

\par\medskip
{%
    
    \centering
    \includegraphics[width=\linewidth,trim=22bp 12bp 6bp 5bp,clip]
    {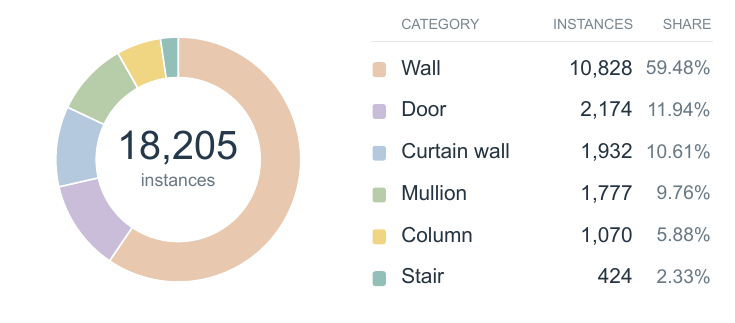}\par
    \captionof{figure}{\textbf{IFC element distribution across the six annotated architectural categories.}}
    \label{fig:instance_distribution}
    \par
}

\clearpage

\begin{figure*}[t]
    \centering
    \includegraphics[width=\textwidth,trim=0bp 117bp 0bp 0bp,clip,keepaspectratio]{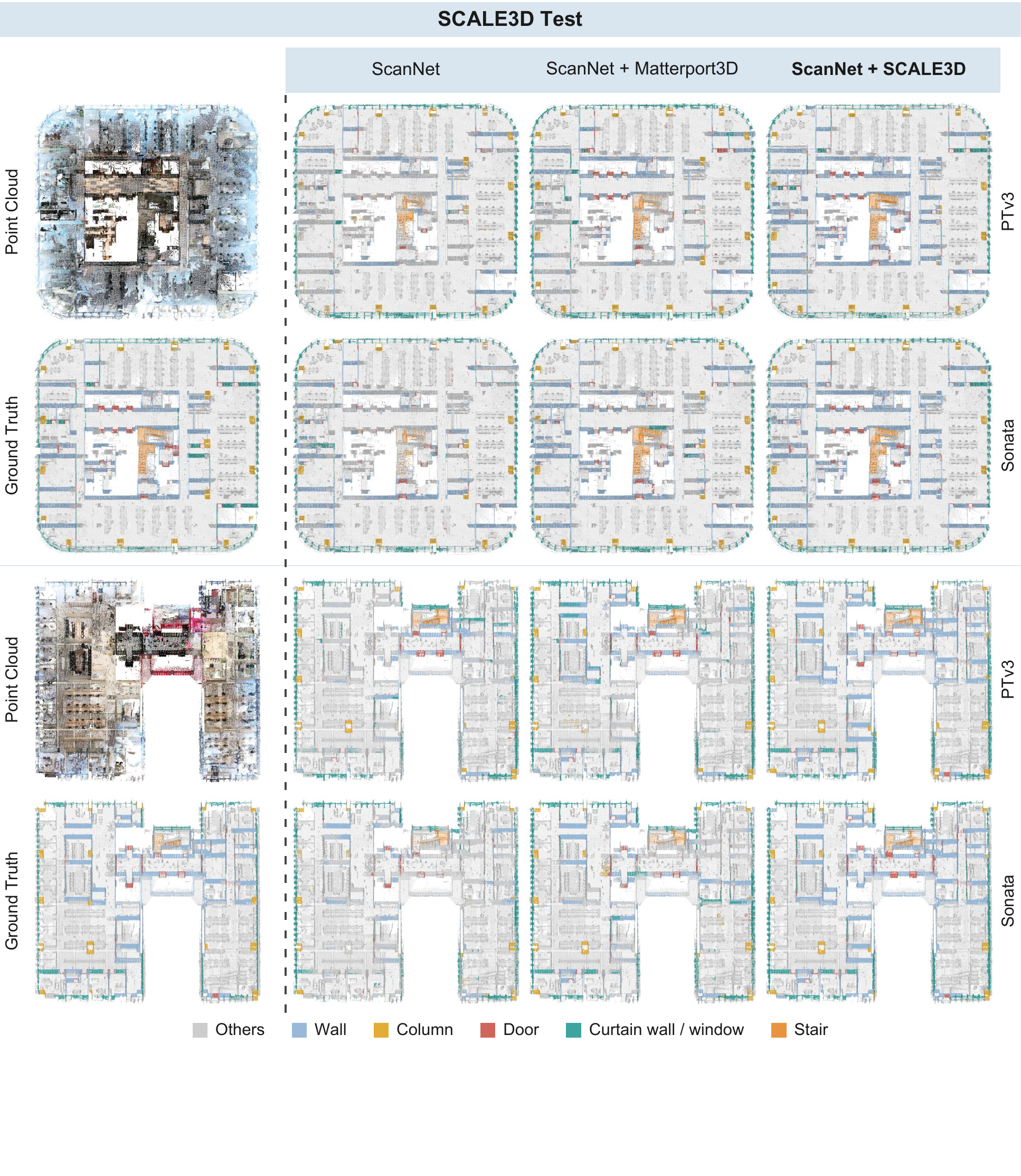}
    \caption{Additional semantic segmentation examples on the \methodname{} test set. The ScanNet and ScanNet + Matterport3D columns show draft placeholders rendered from manually edited point labels. The ScanNet + \methodname{} column shows the archived predictions.}
    \label{fig:supp-scale3d-semantic}
\end{figure*}

\twocolumn[{%
\begin{minipage}{\textwidth}
\section{Additional Qualitative Results}
\label{app:cv4aec-qualitative}

Figure~\ref{fig:supp-cv4aec-reconstruction} shows CV4AEC 2024~\citep{cv4aec2024} input scans and ground-truth IFC models alongside draft reconstruction panels.
Figure~\ref{fig:supp-scale3d-semantic} shows two held-out \methodname{} scenes beyond the semantic segmentation examples in the main paper.

\medskip

{%
    \centering
    \includegraphics[width=\textwidth,trim=0bp 24bp 0bp 0bp,clip,keepaspectratio]{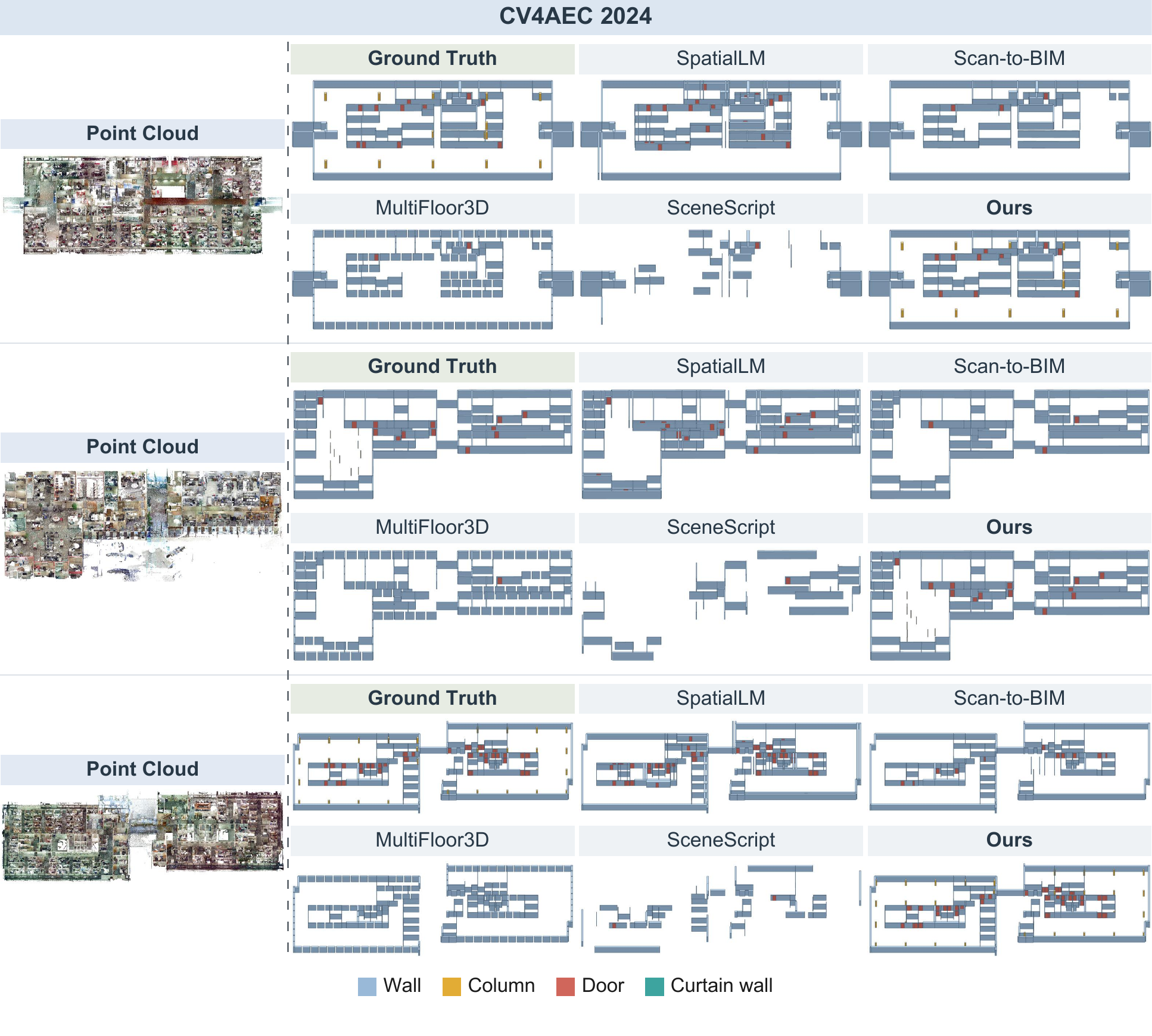}\par
    \captionof{figure}{IFC reconstruction layout on CV4AEC 2024. Each scene shows the input point cloud on the left and the ground truth at the upper left of the comparison grid. The method panels are draft placeholders rendered from manually edited IFC geometry.}
    \label{fig:supp-cv4aec-reconstruction}
    \par
}
\end{minipage}
}]

\clearpage

\clearpage

\section{Implementation Details}
\label{app:scene-understanding-implementation}

\subsection{Scan-to-CAD Training Details}
\label{app:scan-to-cad-training}
For both semantic parsing stages, we fine-tune Sonata using LoRA with rank 128 and a Point Transformer V3 semantic decoder~\citep{wu2025sonata,hu2022lora,wu2024ptv3}.
Training follows the official implementation and configuration for 1,200 steps with a batch size of 24 on four A100-40G GPUs.
Whole-floor inference follows the overlapping-window setup described under ``Architectural Semantic Parsing'' in the main paper.
For geometric refinement, we set the interior-wall support threshold to 50\% and minimize the main paper's wall-junction connectivity objective using Adam~\citep{kingma2015adam} with a learning rate of $10^{-4}$ for 400 iterations.

\subsection{Semantic and Instance Segmentation}
\label{app:segmentation-implementation}

For semantic segmentation, PTv3~\citep{wu2024ptv3} is trained from scratch.
The pretrained Sonata encoder~\citep{wu2025sonata} is frozen, and only its attached PTv3 decoder is fine-tuned.
Joint training across datasets follows Point Prompt Training~\citep{wu2024ppt}.
Whole-floor point clouds are processed in $40\,\mathrm{m}\times40\,\mathrm{m}$ windows with a $5\,\mathrm{m}$ overlap.
For points shared by multiple windows, we average their softmax class-probability vectors and assign the class with the highest mean probability.

For instance segmentation, the PTv3 baseline uses PointGroup~\citep{jiang2020pointgroup}, alongside Sonata with an instance decoder.
Inputs use the same block partitioning as semantic segmentation.

\subsection{Floorplan Estimation}
\label{app:floorplan-implementation}

We derive room polygons, room masks, wall lines, and corners from the IFC models aligned with the scanned point clouds.
Room polygons are extracted from IfcSpace annotations~\citep{buildingsmartIFC} and converted into room masks when required.
Wall lines follow the centerlines of IFC walls, and corners are derived from the resulting wall-line geometry.

\section{Agentic CAD Generation}
\label{sec:agentic_cad}

Recent commercial models such as GPT-6 Astra~\citep{openai2026gpt6astra} have shown promising 3D generation through agents that control modeling software.
Although agent-based Scan-to-BIM has been explored~\citep{pan2026agentbim,wang2026agent2bim}, open-source implementations for direct comparison and practical reuse are still lacking.
We therefore implement a simple agent baseline on \methodname{} that generates editable whole-floor IFC models from point-cloud input, and will release its code.
The agent alternates point-cloud observation, parameterized modeling calls, and inspection of exported geometry.

\paragraph{Scan-grounded observation.}
The reconstruction input consists of the point cloud and views derived from it, including a cut-top overview, horizontal sections, and local elevations; reference IFC models and semantic labels are not supplied to the agent.
An optional alignment step estimates the dominant horizontal axes while preserving an inverse transform to the original coordinates.
The agent can extract axis-aligned or oriented point-cloud crops, measure local profiles, and inspect the same region from different viewpoints.
Camera motion, an occupancy-grid map, and near clipping support navigation and remove nearby occluders from the current view.
Each crop retains its coordinates and source association for subsequent modeling and inspection.

\paragraph{Function-based construction.}
The agent builds walls first, specifying endpoints, thickness, base elevation, and height.
Doors and unclassified openings are then placed relative to a host wall, which constrains their position and orientation.
Additional functions create rectangular or round columns, frame members, and stair flights with landings.
A curtain wall is specified as a bounded region with a measured spacing and offset, which the harness expands into repeated mullions and glazing panels without separate placement actions for each member.
Whole-cloud bounds constrain element extents, while proposed wall connections can be inspected and applied to maintain consistent junctions.
Floor and ceiling surfaces are excluded from this reconstruction scope.

\paragraph{Checkpointed feedback.}
The harness compiles the parameters into native IFC elements and relationships, then reopens the exported IFC for geometric checks.
The agent compares IFC and scan plan sections or elevations, inspects discrepancies in local crops, and updates the relevant objects.
These checks guide coarse geometric repair; agreement in a section does not establish semantic correctness or complete reconstruction.
Versioned parameters, crop evidence, and tool-call traces are retained per scene, with lightweight checkpoints for rollback and continuation.
The agent can export an approximate model together with its remaining gaps without treating it as fully accepted.

\paragraph{Qualitative examples.}
We generated four floor-scale reconstructions with major wall layouts and selected columns, hosted doors, curtain walls, frames, and stairs.
They are approximate editable candidates: missing elements and uncertain geometry or semantics remain.
The four examples use no reference IFC geometry and are presented as workflow demonstrations rather than a quantitative comparison of different agent--model combinations.

\clearpage

\twocolumn[{%
\begin{minipage}{\textwidth}
\section{More Data Visualizations}
\label{app:more-data-visualizations}

Figure~\ref{fig:supp-additional-dataset-examples} shows eight additional \methodname{} scenes with aligned point clouds, IFC models, IFC-derived semantic and instance annotations, and floorplans.

\medskip

{%
    \centering
    \includegraphics[page=1,width=\textwidth,keepaspectratio]{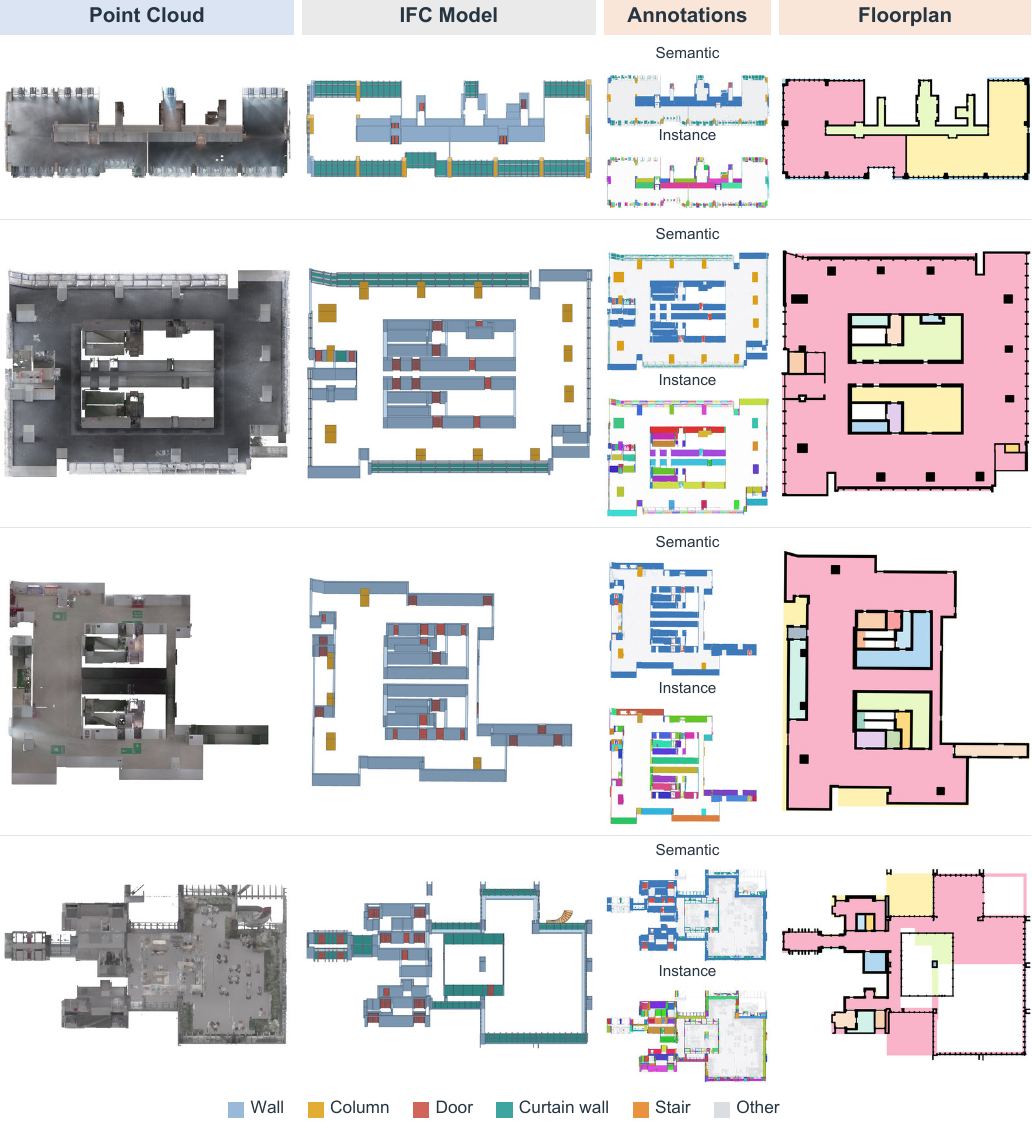}\par
    \captionof{figure}{Additional \methodname{} scenes. Floorplan colors mark native room polygons or regions inferred from IFC geometry for visualization. Local surface gaps in point-cloud views are filled for visualization.}
    \label{fig:supp-additional-dataset-examples}
    \par
}
\end{minipage}
}]

\clearpage

\twocolumn[{%
\begin{minipage}{\textwidth}
    \captionsetup{type=figure}
    \ContinuedFloat
    \centering
    \includegraphics[page=2,width=\textwidth,keepaspectratio]{figures/dataset_examples/more_data_visualizations.pdf}\par
    \caption[]{Additional \methodname{} scenes (continued).}
\end{minipage}
}]

\end{document}